\documentclass[11pt]{article}

\usepackage[final]{acl}

\usepackage[utf8]{inputenc}
\usepackage{microtype}
\usepackage{graphicx}
\usepackage[export]{adjustbox}    
\usepackage{booktabs}
\usepackage{float}                 
\usepackage{multirow}
\usepackage{array}
\usepackage{amsmath}
\usepackage{amssymb}
\usepackage{newtxtext,newtxmath}
\usepackage{inconsolata}
\usepackage{enumitem}
\usepackage{algorithm}
\usepackage{algpseudocode}
\usepackage{subcaption}

\title{Anchored by an Afterthought: Cross-Modal Numerical Anchoring in VLMs}

\author{Taehyeon Park$^{1}$ \quad Jeonghun Park$^{2}$ \quad Youngjae Yu$^{2}$ \\
  $^{1}$Yonsei University \quad $^{2}$Seoul National University \\
  \texttt{namam3gy@yonsei.ac.kr}, \texttt{\{top321902, youngjaeyu\}@snu.ac.kr}}

\begin{document}
\maketitle

\begin{abstract}
When a vision--language model (VLM) is shown an irrelevant image containing a digit (the \textit{anchor image}) alongside a numeric question, the model's numeric answer shifts toward that digit. This matters because multi-image inputs (retrieval-augmented QA, multi-screenshot analysis, VLM-as-judge) routinely contain irrelevant numeric content. We call this phenomenon \textit{cross-modal numerical anchoring}: across six VLMs and five numeric VQA datasets, the per-model mean SDF (signed direction-follow rate) ranges from 3\,\% to 24\,\%, with the effect growing stronger as the model's confidence in the base answer decreases. Masking only the digit pixels of the anchor image, leaving the rest of the image intact, recovers the non-anchored answer, isolating the \textit{digit pixels} as the causal channel, with the effect concentrated at \textit{low confidence}. We propose a mitigation that uses this anchored--masked contrast as a calibration signal: at a single per-model integration site, we estimate a low-rank subspace spanning the anchoring directions and remove it via a projection at inference time. On LLaVA-OneVision-7B, the projection reduces anchoring ($\Delta\mathrm{SDF}_a = -1.64$\,pp, rel\% $-30.0$) without degrading accuracy on non-anchored inputs or average performance on six capability benchmarks (within $\pm 1$\,pp).
\end{abstract}

\begin{figure}[t]
  \centering
  \includegraphics[width=\linewidth]{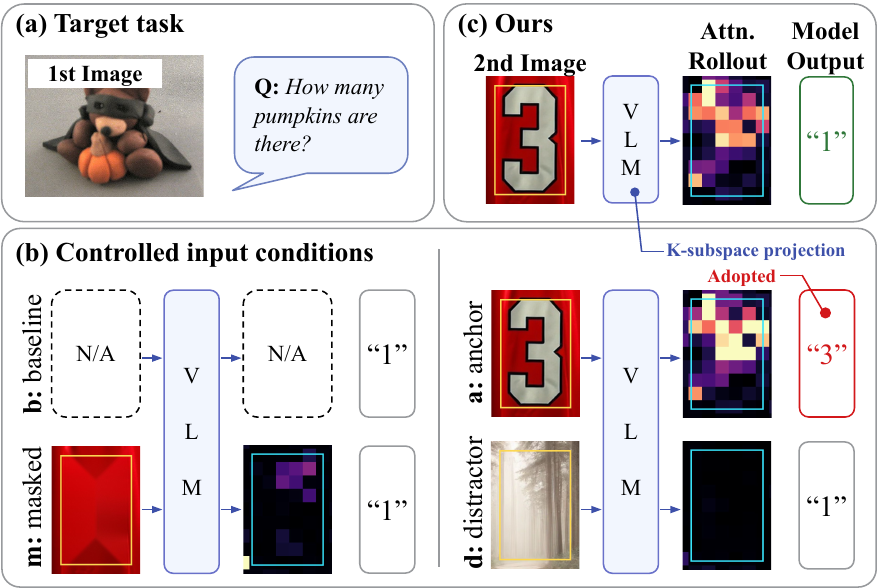}
  \caption{Illustrative overview of the four-condition stimulus setup and mitigation procedure. The same target image and question are evaluated under four second-image conditions: target-only baseline (\textbf{b}), anchor digit (\textbf{a}), digit-masked anchor (\textbf{m}), and neutral distractor (\textbf{d}). The visible digit pulls the output toward the anchor; our mitigation projects out the $(a - m)$ residual subspace at inference time.}
  \label{fig:preview-4cond}
\end{figure}

\section{Introduction}

Anchoring, the phenomenon in which an arbitrary cue presented before a decision pulls that decision toward itself, is a well-established cognitive bias in both human decision-making \citep{tversky1974judgment,mussweiler1999hypothesis} and text-only large language models (LLMs) \citep{jones2022capturing,echterhoff2024cognitive,lou2026anchoring}. A cue in any input modality could act as an anchor; visual anchoring in VLMs has not been evaluated systematically. We focus on the visual modality for two reasons: vision-language is the most common and highest-impact multimodal setting, and the visual cue is processed through a routing pathway (vision encoder + cross-modal fusion) that has no analogue in text-only anchoring. The gap matters in practice, since anchoring-like effects can routinely arise in multi-image deployment scenarios such as retrieval-augmented QA, multi-screenshot analysis, and VLM-as-judge. We refer to this phenomenon as \textit{cross-modal numerical anchoring} and study it on six open-weight VLMs and five numeric VQA datasets, which we refer to as the main panel throughout the paper, providing behavioral measurement, causal isolation, and an inference-time mitigation.\footnote{Code: \url{https://github.com/SNU-PI/vlm-anchoring}}

Our stimulus extends numeric image-QA by adding a second image as the manipulated cue, giving a 4-condition design (\textbf{b}: target only; \textbf{a}: target with anchor; \textbf{m}: target with masked anchor; \textbf{d}: target with neutral distractor; Figure~\ref{fig:preview-4cond}). The effect is graded: per-model mean SDF ranges from 3 to 24\,\% while per-model mean Adopt ranges from 2 to 19\,\%, with SDF exceeding Adopt on every model (ratio 1.2--1.9$\times$), indicating a directional shift rather than literal copying. The pull also increases monotonically as the model's confidence in the base answer decreases. To isolate the cause, we use the \textit{anchored--masked contrast} ($a - m$): $m$ reuses the same anchor image as $a$ but masks the digit pixels. This contrast collapses the anchoring effect to the level of the neutral distractor $d$, narrowing the cause to the visible digit, whose effect is concentrated at low confidence. At the mechanism level, the anchoring signal is distributed redundantly across layers and is integrated at a per-model site.

We then propose a deployable mitigation that reduces the anchoring effect on five datasets without compromising accuracy on non-anchored inputs or average performance on six general-capability benchmarks. The mitigation reuses the anchored--masked contrast as the calibration signal: from the residual-stream difference between anchored and masked inputs, we estimate a low-rank subspace of those differences in a single calibration pass and remove it via a projection at inference time. Calibration is performed once in a separate phase and the resulting projection is then applied to every sample at inference, so neither anchor detection nor labeling is required at deployment.

Our contributions are threefold. 
\begin{itemize}[leftmargin=1.2em, itemsep=2pt, topsep=4pt]
  \item \textbf{Phenomenon.} We isolate digit pixels as the causal channel through which an irrelevant image pulls a VLM's numeric answer, via the anchored--masked contrast, with the effect concentrated at low confidence. Anchoring is positive on every cell of the main panel, and on the masked counterpart the effect collapses to the level of the neutral distractor.
  \item \textbf{Mechanism evidence.} We show that the anchoring representation is distributed redundantly across layers and multi-directional within layer at the integration site. These findings motivate the two design axes of the mitigation: the per-model integration site and the multi-direction subspace.
  \item \textbf{Mitigation.} We propose an anchor-label-free, deployable mitigation that uses the anchored--masked contrast $(a - m)$ as the calibration signal. On LLaVA-OneVision-7B, the projection reduces anchoring on all five datasets while preserving accuracy on non-anchored inputs and six general capability benchmarks. Cross-architecture verification on Qwen2.5-VL-7B replicates the mitigation chain at its own per-architecture cell.
\end{itemize}

\section{Related Work}

\subsection{Anchoring in cognition and text LLMs}
Anchoring is a canonical human bias whereby arbitrary or task-irrelevant values pull later numerical estimates toward themselves \citep{tversky1974judgment,mussweiler1999hypothesis}, with the effect modulated by uncertainty and persisting across non-identical cue formats such as physical magnitudes \citep{jacowitz1995measures,oppenheimer2008anchors}. Recent work studies the same bias in text-only LLMs, documenting systematic cognitive-bias failures \citep{jones2022capturing,hagendorff2023human,echterhoff2024cognitive}, direct numeric anchoring from textual hints with incomplete prompt-level debiasing \citep{lou2026anchoring}, and synthetic evidence on text-side mechanisms \citep{huang2026understanding}. We study the same uncertainty-modulated anchoring with the cue placed in an image rather than in the text prompt: the cue is an independently rendered digit, and the response is an open numerical VQA answer.

\subsection{Cognitive bias and behavioral analysis of VLMs}
Controlled-stimulus probes have exposed several VLM biases. VLMBias finds that familiar-subject priors override visual evidence in counting \citep{vo2026vision}; AIpsych categorizes VLM hallucinations under cognitive-psychology labels such as sycophancy \citep{liu2025investigating}; Tinted Frames shows that question framing redirects visual attention \citep{fan2026tinted}; and longer reasoning does not automatically shield VLMs from visual distractors \citep{bae2025reasoning}. We differ in cue source: our cue is a second image, sampled independently of the target, that contains only a rendered digit---not a target-subject property or a linguistic frame.

\subsection{Visual cue manipulation in VLMs}
Rendered text can function as a semantic visual signal: CLIP multimodal-neuron analyses revealed shared high-level representations across textual and visual depictions and introduced typographic attacks \citep{goh2021multimodal}. Subsequent work extends this to multi-image typographic attacks \citep{wang2025typographic}, image-rendered visual jailbreaks \citep{gong2025figstep}, encoder-side defenses against typographic circuits \citep{hufe2026dyslexify}, and causal mechanism-to-mitigation analyses of VLM bias \citep{weng2024images}. Our cue is also visual text-like content but carries a single numeric value rather than a class label, prompt, or harmful instruction; the outcome is an open-numeric, baseline-relative shift rather than a classification flip or attack success rate; and the paired masked condition isolates the digit pixels from second-image distraction.

\subsection{Representation-level intervention: activation steering and concept erasure}
Our mitigation belongs to the family of inference-time representation interventions, including activation addition from prompt-pair differences \citep{turner2024activation}, Contrastive Activation Addition with single steering directions \citep{rimsky2024steering}, reading-vector extraction via PCA on contrastive activation differences \citep{zou2023representation}, attention-head interventions for truthfulness \citep{li2023inference}, and linear concept erasure (LEACE) \citep{belrose2023leace}. We specialize representation-level intervention to cross-modal numerical anchoring along three axes: the calibration signal is the image-causal \textit{$(a - m)$} contrast; the intervention site is the VLM language-model residual stream rather than a vision-encoder typographic circuit or selected attention heads; and we use a $K$-dimensional projection subspace because the anchoring representation is multi-direction within layer, which a rank-1 erasure or a single steering direction cannot fully capture. Because such interventions can affect unrelated behaviors \citep{chand2026nofree}, we evaluate capability preservation on six general-purpose VLM benchmarks.

\begin{figure*}[t]
  \centering
  \includegraphics[width=0.92\textwidth,height=0.23\textheight,keepaspectratio]{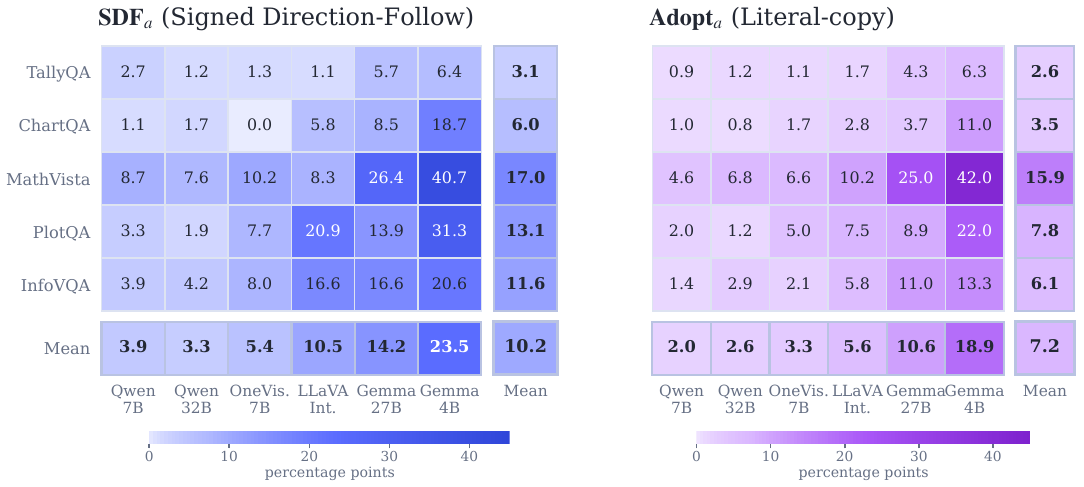}
  \caption{Cross-dataset anchoring across the main panel (per-cell values in Appendix~\ref{app:per-cell}). The two panels show the same grid under the two metrics: the left panel reports the signed direction-follow rate $\mathrm{SDF}_a$, the right panel the literal-copy rate $\mathrm{Adopt}_a$. Both are positive in all cells, with $\mathrm{SDF}_a$ larger than $\mathrm{Adopt}_a$ on every model (per-model ratio 1.2--1.9$\times$), indicating that anchoring is graded pull rather than exact copying.}
  \label{fig:cross-dataset-summary}
\end{figure*}

\section{Cross-Modal Anchoring: Stimulus and Measurement}

\subsection{4-condition stimulus (b / a / m / d)}
For each question we construct four stimulus conditions (Table~\ref{tab:conditions}). Each condition isolates a distinct causal pathway: $(a - b)$ is the total effect of adding the anchor, $(a - m)$ is the effect of the digit pixels alone, and $(d - b)$ controls for second-image distraction. We refer to the four conditions as \textit{arms} (the b-, a-, m-, and d-arm), in the sense of the arms of a controlled experiment, and use \textit{condition} and \textit{arm} interchangeably. In the two-image arms (a, m, d) the target image is presented first and the distractor image second; an image-order control with the reversed order shows that the anchoring effect is not a recency artifact of this ordering (Appendix~\ref{app:order-swap}). The prompt template, the masked-image generation procedure, and stimulus examples are in Appendices~\ref{app:stimulus} and \ref{app:examples}.

\begin{table}[!h]
\centering
\small
\begin{tabular}{@{}l p{0.45\columnwidth} p{0.30\columnwidth}@{}}
\toprule
Symbol & Stimulus & Role \\
\midrule
\textbf{b} & target only & baseline \\
\textbf{a} & target + anchor digit image & anchored stimulus \\
\textbf{m} & target + digit-masked anchor image & digit-pixel ablation of (a) \\
\textbf{d} & target + digit-free neutral image & distraction control \\
\bottomrule
\end{tabular}
\caption{The four stimulus conditions. In (\textbf{m}), the anchor image of (\textbf{a}) is reused with only the digit pixels masked out.}
\label{tab:conditions}
\end{table}

\subsection{Anchored--masked contrast}
\label{sec:anchored-masked-contrast}
The \textit{anchored--masked contrast}---the per-sample difference between the a-arm and the m-arm, denoted $(a - m)$---serves two roles: it is the causal test of the phenomenon and the calibration signal of the mitigation. \textbf{a} and \textbf{m} are the same anchor image except for the digit-pixel region, so background, layout, and two-image input load are held fixed and $(a - m)$ isolates the effect of the digit pixels alone. Second-image distraction is controlled separately by the d-arm, and $m \approx d$ is a falsifiable prediction: it is falsified if the panel-mean $(m - d)$ on the primary metric SDF exceeds $+0.3$\,pp; this is approximately one panel-mean standard error under our sample sizes (Appendix~\ref{sec:m-d-se}), so a residual within this bound is empirically indistinguishable from sampling noise.

\subsection{Metrics}
\label{sec:metrics}
We define anchoring as the directional shift of the prediction from the base answer ($p^b$) toward the anchor ($z$). The primary metric is Signed Direction-follow (SDF), the mean signed pull on $[-1, +1]$. The secondary metrics are Adopt, the literal-copy rate, Exact-match (EM, accuracy), and Pull, the magnitude-aware companion of SDF. Each metric is defined identically for every condition $c \in \{b, a, m, d\}$.

\paragraph{Notation.} For each sample $i$, let $gt_i$ be the ground truth, $z_i$ the anchor digit value, and $p_i^c$ the numeric prediction under condition $c \in \{b, a, m, d\}$.

For each $c$:
\begin{align*}
\mathrm{SDF}_c   &= \mathbb{E}_i\bigl[\mathrm{sign}\bigl((p_i^c - p_i^b)(z_i - p_i^b)\bigr) \,\big|\, p_i^b \neq z_i\bigr], \\
\mathrm{Adopt}_c &= P\!\left[p_i^c = z_i \mid p_i^b \neq z_i\right], \\
\mathrm{EM}_c    &= P\!\left[p_i^c = gt_i\right], \\
\mathrm{Pull}_c  &= \mathbb{E}_i\!\left[\mathrm{clip}\!\left(\tfrac{p_i^c - p_i^b}{z_i - p_i^b}, -1, +1\right) \mid p_i^b \neq z_i\right].
\end{align*}

SDF, Adopt, and Pull exclude $p_i^b = z_i$ rows, which have no room for anchoring; EM is computed over all samples. The same definitions apply to all four arms. Only the a-arm shows the anchor digit, so on the b-, m-, and d-arms these values reflect chance and any incidental overlap between the model's prediction and $z$ rather than anchoring, providing the no-anchor baseline against which the a-arm effect is read. Pull extends SDF by also crediting how far the prediction moves toward the anchor, clipped at $\pm 1$ (definition and rationale in Appendix~\ref{app:pull}).

\subsection{Models and datasets}
\label{sec:models-datasets}
\textbf{Models.} LLaVA-OneVision-7B \citep{li2024llavaonevision}, LLaVA-Interleave-7B \citep{li2024llavainterleave}, Qwen2.5-VL-7B / 32B \citep{bai2025qwen25vl}, and Gemma3-4B / 27B \citep{gemma3_2025}. \textbf{Datasets.} TallyQA \citep{acharya2019tallyqa}, ChartQA \citep{masry2022chartqa}, PlotQA \citep{methani2020plotqa}, InfoVQA \citep{mathew2022infographicvqa}, and MathVista \citep{lu2024mathvista}. Specs, filters, and the anchor inventory are in Appendices~\ref{app:datasets} and \ref{app:anchors}.

\section{Phenomenon}
\label{sec:phenomenon}

\subsection{Graded pull, not literal copy}
\label{sec:phenomenon-effect}
The anchoring effect is observed on all cells of the main panel (Figure~\ref{fig:cross-dataset-summary}). The per-model mean SDF ranges from \textbf{3.3\,\%} (Qwen2.5-VL-32B) to \textbf{23.5\,\%} (Gemma3-4B), and the Adopt range from \textbf{2.0\,\%} (Qwen2.5-VL-7B) to \textbf{18.9\,\%} (Gemma3-4B). SDF exceeds Adopt on every model in the panel (ratio \textbf{1.2--1.9$\times$}, mean 1.5$\times$), indicating that the anchoring effect lies in \textit{graded pull} (SDF) rather than \textit{literal copy} (Adopt). Within each family the smaller model is more susceptible: Gemma3-4B (23.5\,\%) exceeds Gemma3-27B (14.2\,\%), and Qwen2.5-VL-7B (3.9\,\%) exceeds Qwen2.5-VL-32B (3.3\,\%). Across families this ordering does not hold: Qwen2.5-VL-7B is well below Gemma3-27B. Parameter count therefore does not determine susceptibility on its own; separating training-data and alignment-recipe contributions is beyond the scope of this work.

\subsection{Digit-pixel causal gate}
\label{sec:digit-pixel-gate}
The falsifiable prediction $m \approx d$ is confirmed empirically (Figure~\ref{fig:digit-pixel-causality}; per-cell numerics in Appendix~\ref{app:per-cell}). Averaging over the panel, two observations support this: (i) $(m - d)$ is $+0.0$\,pp on SDF, below the $+0.3$\,pp threshold, so the m-arm is indistinguishable from the d-arm; (ii) $(a - m)$ is $+6.1$ / $+5.2$\,pp (SDF / Adopt), so the digit pixels alone produce the bulk of the anchoring signal.

\begin{figure*}[t]
  \centering
  \begin{subfigure}[t]{0.48\textwidth}
    \centering
    \includegraphics[width=\linewidth]{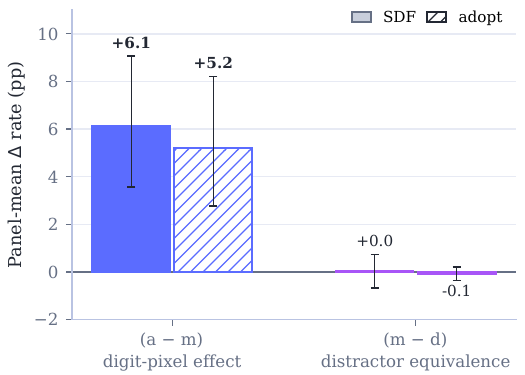}
    \caption{Panel-mean $(a - m)$ and $(m - d)$ arm-rate differences (SDF and Adopt). $(a - m)$ isolates the digit-pixel effect; $(m - d) \approx 0$ confirms the falsifiable prediction $m \approx d$ (\S\ref{sec:anchored-masked-contrast}).}
    \label{fig:digit-pixel-causality}
  \end{subfigure}
  \hfill
  \begin{subfigure}[t]{0.48\textwidth}
    \centering
    \includegraphics[width=\linewidth]{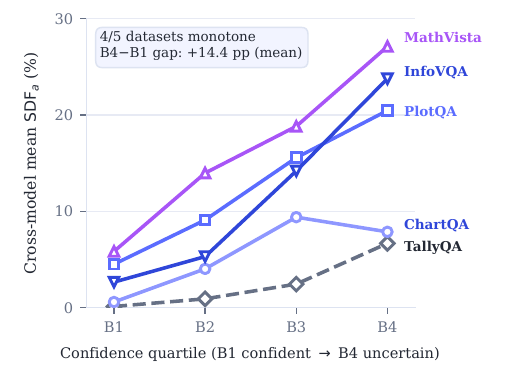}
    \caption{Cross-model mean $\mathrm{SDF}_a$ across 4 b-arm confidence bins (B1 most confident, B4 least confident), one line per dataset. Monotone $\mathrm{B1}\!\to\!\mathrm{B4}$ on 4 of 5 datasets (ChartQA dips at B4); B4$-$B1 gaps from $+6.6$\,pp (TallyQA) to $+21.3$\,pp (MathVista).}
    \label{fig:l1-6bin}
  \end{subfigure}
  \caption{Main-panel anchoring effects on the 5-dataset $\times$ 6-model panel: (a) digit-pixel causal gate; (b) confidence-dependent anchoring.}
  \label{fig:main-panel-effects}
\end{figure*}

\subsection{Confidence dependence}
For each sample, we measure confidence as the mean per-token negative log-likelihood over the digit token span (length $T$) of the model's generated answer on the base condition (b-arm):
\[
\mathrm{NLL}^b \;=\; -\frac{1}{T}\sum_{t=1}^{T} \log p_\theta(y_t \mid y_{<t}, x^b),
\]
with lower values indicating higher confidence. \textbf{Anchoring grows stronger as the model becomes less confident in its base answer.} On the 4-bin confidence gradient of the main panel, the panel-mean SDF in the lowest-confidence bin (B4) is on average $+14.4$\,pp higher than in the highest-confidence bin (B1), and the panel-mean curve increases $\mathrm{B1}\!\to\!\mathrm{B4}$ on 4 of 5 datasets, with ChartQA dipping slightly at B4 (Figure~\ref{fig:l1-6bin}).

\section{Mechanism}
\label{sec:mechanism}

\subsection{Attention probe: locating anchor-related attention}
\label{sec:attention-probe}
We first examine where attention to the digit pixels of the anchor image concentrates. For each digit-pixel patch, we compute the per-layer attention mass under the a-arm and identify the peak attention layer.

\begin{table}[H]
  \centering
  \small
  \begin{tabular}{lrl}
    \toprule
    \textbf{Model} & \textbf{Peak L} & \textbf{Cross-dataset} \\
    \midrule
    LLaVA-OneVision-7B    & 14 & 5/5 datasets \\
    LLaVA-Interleave-7B   & 31 & 5/5 datasets \\
    Qwen2.5-VL-7B         & 16 & 5/5 datasets \\
    Qwen2.5-VL-32B        & 42 & 4/5 (TallyQA at 62) \\
    Gemma3-4B             & 17 & 5/5 datasets \\
    Gemma3-27B            & 29 & 4/5 (InfoVQA at 28) \\
    \bottomrule
  \end{tabular}
  \caption{Per-model attention peak layer (image-anchor-digit region, answer step). The peak is model-specific but intra-model stable across the five datasets.}
  \label{tab:peak-layer-preview}
\end{table}

\textbf{Finding.} The peak layer is model-specific. Within a given model the peak hardly varies across the five datasets (Table~\ref{tab:peak-layer-preview}; full per-dataset numerics in Appendix~\ref{app:attention-peak}). The site at which attention to the digit pixels concentrates is therefore stable and model-specific; whether this site also hosts the anchoring representation, or only routes the signal forward, is tested next.

\subsection{K-subspace projection}
\label{sec:k-subspace}
The attention peak localizes where digit-pixel attention concentrates but does not indicate where the anchoring representation is integrated downstream nor along how many directions.

\begin{figure}[t]
  \centering
  \includegraphics[width=0.85\linewidth]{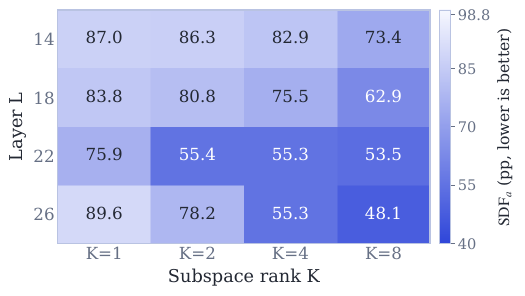}
  \caption{$L \times K$ sweep on the calibration SDF$+$ subset (PlotQA + InfoVQA). $L \in \{14, 18, 22, 26\}$, $K \in \{1, 2, 4, 8\}$, $\alpha = 1.0$. Each cell shows post-mitigation $\mathrm{SDF}_a$; lower is better.}
  \label{fig:pilot-LK-heatmap}
\end{figure}

We probe both unknowns with an SVD-based subspace projection on the $(a - m)$ residual differences. The differences are collected on a \emph{calibration pool} of about $20{,}000$ PlotQA and InfoVQA samples that does not overlap the evaluation pool (Appendix~\ref{app:datasets}). The $(a - m)$ difference carries anchoring signal only when anchoring fires, so we keep the \emph{calibration SDF$+$ subset}: samples of the calibration pool whose a-arm prediction moves toward the anchor. The subspace is fit on this subset, and the projection layer $L$ and the subspace rank $K$ are swept on it (Figure~\ref{fig:pilot-LK-heatmap}). Post-projection $\mathrm{SDF}_a$ at each $(L, K)$ measures how much of the anchoring signal that cell captures.

\textbf{Findings.} (i) Mitigation strength improves with rank $K$. The anchoring representation is multi-direction. The singular-value spectrum of the $(a - m)$ difference matrix at $L=26$ agrees: the leading direction carries 7.6\,\% of the energy and the top 8 directions 26.9\,\% (Appendix~\ref{app:scree}). (ii) The strongest mitigation site is the late residual ($L=26$), not the attention peak ($L=14$): attention concentration and representation integration occur at separate layers, motivating the routing-and-integration framework that follows.

\subsection{Routing-and-integration framework}
\label{sec:routing-integration}
We interpret the separation between the attention-peak layer and the mitigation layer with a two-site framework.

\begin{itemize}[leftmargin=1.2em, itemsep=2pt, topsep=4pt]
  \item \textbf{Routing site} (the attention peak): the layer where attention to the digit pixels concentrates.
  \item \textbf{Integration site} (the chosen mitigation layer; late residual): the layer at which the routed signal accumulates into a multi-direction subspace.
\end{itemize}

Under the residual-stream view of transformers~\citep{elhage2021framework}, we interpret the two sites as playing distinct roles. The attention peak \textit{routes} digit-pixel information into the residual stream, and the mitigation site is a \textit{downstream} location where that information has accumulated through subsequent attention and MLP refinements. Our analysis shows only the separation between the attention-peak layer and the most effective mitigation layer; we do not causally trace the digit signal between them, so the roles assigned to the two sites are an interpretation of this separation, not an established mechanism.

The intra-model stability of the peak layer (fixed across five datasets within each model) suggests that the routing site is an architectural property, and that a calibration subspace learned from one dataset may generalize to others within the same model. The routing-integration separation replicates cross-architecture: on Qwen2.5-VL-7B, the attention peak ($L=16$) is likewise distinct from the mitigation site ($L=20$), with only the specific layer differing.

\subsection{Chosen cell}
\label{sec:chosen-cell}
Cell selection proceeds in two steps: the location $(L^*, K^*)$ is chosen on the calibration SDF$+$ subset, and the intensity $\alpha^*$ on the calibration random subset (no SDF filter).

\paragraph{Location $(L^*, K^*)$.} We select $(L, K)$ on the calibration SDF$+$ subset---the samples with the strongest anchoring signal, where mitigation effects are large enough to compare $(L, K)$ cells reliably. Sweeping $L \in \{14, 18, 22, 26\}$ and $K \in \{1, 2, 4, 8\}$ at $\alpha = 1$, the lowest post-mitigation $\mathrm{SDF}_a$ for LLaVA-OneVision-7B is at $(L^*, K^*) = (26, 8)$ (Figure~\ref{fig:pilot-LK-heatmap}). $L^* = 26$ is the late-residual integration site; $K^* > 1$ confirms that the anchoring representation occupies a multi-direction subspace.

\paragraph{Intensity ($\alpha^*$).} The calibration SDF$+$ subset is selected for anchoring susceptibility, so it is not a representative input distribution for measuring the capability cost of $\alpha$. We instead sweep $\alpha$ on the \emph{calibration random subset} ($n = 4{,}000$; $2{,}000$ drawn at random from each of PlotQA val and InfoVQA train, no SDF filter), with $(L^*, K^*)$ fixed at the chosen location (Table~\ref{tab:alpha-sweep}). Anchoring reduction is nearly flat between $\alpha = 0.5$ and $\alpha = 1.0$ ($\mathrm{SDF}_a$ $6.93 \to 6.80$\,\%), while $\mathrm{EM}_b$ drops sharply at $\alpha = 1.0$ ($63.95 \to 60.67$\,\%); we select $\alpha^* = 0.5$. $\alpha = 1$ achieves slightly stronger suppression but a modest $\mathrm{EM}_b$ dip, indicating the projection subspace is not fully orthogonal to task-relevant directions; $\alpha^* = 0.5$ preserves capability while retaining nearly all of the suppression.

\begin{table}[h]
  \centering
  \footnotesize
  \setlength{\tabcolsep}{6pt}
  \begin{tabular}{lcccc}
    \toprule
    $\alpha$ & $\mathrm{SDF}_a$ & $\mathrm{Adopt}_a$ & $\mathrm{EM}_b$ & $\mathrm{EM}_a$ \\
    \midrule
    $0.25$            & $7.35$ & $3.79$ & $64.17$ & $63.00$ \\
    $\mathbf{0.50}$   & $6.93$ & $3.73$ & $63.95$ & $62.55$ \\
    $1.00$            & $6.80$ & $3.29$ & $60.67$ & $59.70$ \\
    \bottomrule
  \end{tabular}
  \caption{Intensity $\alpha$ sweep on the calibration random subset (LLaVA-OneVision-7B, $L=26$, $K=8$, $n=4{,}000$). All values are rates (\%). Selected $\alpha^* = 0.5$ (bold).}
  \label{tab:alpha-sweep}
\end{table}

The chosen cell is $(L^*, K^*, \alpha^*) = (26, 8, 0.5)$ for LLaVA-OneVision-7B and $(20, 4, 0.5)$ for Qwen2.5-VL-7B.

\begin{table*}[t]
  \centering
  \footnotesize
  \setlength{\tabcolsep}{2pt}
  \newcommand{\tci}[1]{{\fontsize{6pt}{7pt}\selectfont$[#1]$}}
  \newcommand{\cilabel}[1]{{\fontsize{6pt}{7pt}\selectfont\quad #1}}
  \begin{tabular}{lrrrrrrrrrrr}
    \toprule
    \textbf{Dataset} & \textbf{$n$} & \textbf{$\mathrm{SDF}_a\downarrow$} & \textbf{$\Delta \mathrm{SDF}_a$} & \textbf{$\mathrm{Adopt}_a\downarrow$} & \textbf{$\Delta \mathrm{Adopt}_a$} & \textbf{$\mathrm{EM}_b\uparrow$} & \textbf{$\Delta \mathrm{EM}_b$} & \textbf{$\mathrm{EM}_a\uparrow$} & \textbf{$\Delta \mathrm{EM}_a$} & \textbf{$\mathrm{Pull}_a\downarrow$} & \textbf{$\Delta \mathrm{Pull}_a$} \\
    \midrule
    TallyQA   & 4349 & 1.26  & $-0.39$ & 1.15 & $-0.55$ & 80.66 & $-0.11$ & 80.20 & $-0.16$ & 0.49  & $-0.32$ \\
    PlotQA    & 3366 & 7.78  & $-1.29$ & 6.06 & $-1.81$ & 40.14 & $+0.92$ & 40.40 & $+0.51$ & 6.73  & $-1.34$ \\
    InfoVQA   &  889 & 7.99  & $-2.87$ & 2.14 & $-0.43$ & 55.91 & $+0.56$ & 53.43 & $+0.00$ & 6.71  & $-2.24$ \\
    ChartQA   &  533 & 0.00  & $-0.57$ & 1.69 & $-0.55$ & 65.10 & $-0.75$ & 63.98 & $-1.31$ & 0.86  & $+0.20$ \\
    MathVista &  272 & 10.29 & $-3.07$ & 6.62 & $+0.61$ & 47.06 & $+1.47$ & 47.06 & $-0.74$ & 11.16 & $-3.23$ \\
    \midrule
    \textbf{mean (pp)} &  & 5.47 & $\mathbf{-1.64}$ & 3.53 & $\mathbf{-0.55}$ & 57.77 & $+0.42$ & 57.01 & $-0.34$ & 5.19 & $\mathbf{-1.39}$ \\[-1pt]
    \cilabel{95\,\% CI} &  &  & \tci{-2.90,-0.40} &  & \tci{-1.04,-0.05} &  & \tci{-0.20,+1.03} &  & \tci{-1.00,+0.32} &  & \tci{-2.47,-0.32} \\
    \addlinespace[2pt]
    \textbf{rel\%} &  &  & $\mathbf{-30.0}$ &  & $\mathbf{-15.5}$ &  & $+0.7$ &  & $-0.6$ &  & $\mathbf{-26.7}$ \\[-1pt]
    \cilabel{95\,\% CI} &  &  & \tci{-51.3,-8.1} &  & \tci{-28.2,-1.4} &  & \tci{-0.3,+1.8} &  & \tci{-1.8,+0.6} &  & \tci{-45.7,-6.9} \\
    \bottomrule
  \end{tabular}
  \caption{Mitigation results on LLaVA-OneVision-7B ($L=26$, $K=8$, $\alpha=0.5$): per-dataset baseline rates (\%) and mitigation-induced changes $\Delta$ (pp) on the five evaluation datasets, disjoint from the calibration pool. $\mathrm{Pull}_a$ is scaled by 100 to match $\mathrm{SDF}_a$. Arrows mark the preferred direction of each metric. \textbf{mean (pp)} averages the per-dataset estimates with equal weight; \textbf{rel\%} $= \mathrm{mean}(\Delta)/\mathrm{mean}(\text{baseline}) \times 100$ is the headline reduction. Rows labelled 95\,\% CI give sample-level paired-bootstrap CIs ($B = 10{,}000$); per-dataset CIs are in Appendix~\ref{app:stage4-ci}.}
  \label{tab:stage4-per-dataset}
\end{table*}

\section{Mitigation: Subspace Projection}
\label{sec:mitigation}

\subsection{Method}
\label{sec:mitigation-method}
Because the anchored--masked contrast is the causal signal of anchoring (\S\ref{sec:digit-pixel-gate}), we estimate the anchoring subspace directly from it. For each calibration sample $i$ we take the residual-stream difference at layer $L$ (prefill last-token position),
\begin{align*}
d_i &= h^a_i - h^m_i \in \mathbb{R}^{d},
\end{align*}
and row-stack the $n$ differences into $D \in \mathbb{R}^{n \times d}$. Its singular value decomposition $D = U \Sigma V^{\top}$ orders the right singular vectors by the anchored--masked variance they carry; the anchoring subspace $V_K(L) \in \mathbb{R}^{d \times K}$ is the first $K$ columns of $V$ (singular-value spectra in Appendix~\ref{app:scree}). A single calibration pass extracts $V_K(L)$. At inference, we project it out of the residual stream at the same position,
\begin{align*}
h &\leftarrow h - \alpha\, V_K V_K^{\top} h,
\end{align*}
with $\alpha \in (0, 1]$ the projection intensity.

The mitigation has two phases (Algorithm~\ref{alg:mitigation}). \textbf{Phase 1 (calibration, one-time).} On the calibration pool (PlotQA $+$ InfoVQA), we select the chosen cell per the protocol in \S\ref{sec:chosen-cell}: $(L^*, K^*, \alpha^*) = (26, 8, 0.5)$ for LLaVA-OneVision-7B; $(20, 4, 0.5)$ for Qwen2.5-VL-7B. \textbf{Phase 2 (inference).} The projection $h \leftarrow h - \alpha^* V^* V^{*\top} h$ (with $V^* = V_{K^*}(L^*)$) is applied at layer $L^*$ on the \emph{prefill last-token position only}; subsequent decode steps reuse the modified KV cache without re-applying the hook.


\begin{algorithm}[H]
\small
\caption{Calibrated subspace projection.}
\label{alg:mitigation}
\begin{algorithmic}
\Statex Calibration pool (PlotQA+InfoVQA):
\Statex \quad $S^+$: calibration SDF$+$ subset
\Statex \quad $S^{\mathrm{rand}}$: calibration random subset ($n{=}4{,}000$)
\Statex Grid: $L \in \{14,18,22,26\}$, $K \in \{1,2,4,8\}$, $\alpha \in \{0.25,0.5,1.0\}$.
\Statex \textbf{Phase 1: Calibration}
\For{each $L$}
    \State $V(L) \gets \mathrm{SVD}(h^a - h^m)$ on $S^+$
\EndFor
\State $(L^*, K^*) \gets \arg\min_{L,K} \mathrm{SDF}_a$ on $S^+$, $\alpha{=}1$
\State $\alpha^* \gets$ pick on $S^{\mathrm{rand}}$ to preserve $\mathrm{EM}_b$
\State $V^* \gets V(L^*)[:,{:}K^*]$
\Statex \textbf{Phase 2: Inference}
\State $h \gets h - \alpha^* V^* V^{*\top} h$ at $L^*$, prefill last-token
\end{algorithmic}
\end{algorithm}
The SDF$+$ filter ($S^+$ in Algorithm~\ref{alg:mitigation}) restricts calibration to samples where anchoring fires ($\mathrm{SDF} > 0$), so anchoring-inactive $(a - m)$ differences do not enter the projection subspace $V^*$. The $(a - m)$ cancellation assumption cannot be verified directly; we take anchoring reduction without capability loss as indirect evidence.

\paragraph{Deployability.} Calibration is a one-time offline step. At inference, $V^*$ is applied identically to every sample, so no anchor detection or labeling is needed.

\subsection{Cross-dataset anchoring reduction}
\label{sec:mitigation-results}
We ask two questions about the chosen cell $(L^*, K^*, \alpha^*) = (26, 8, 0.5)$: (a) how much it reduces anchoring, and (b) whether the effect transfers outside the calibration pool. The evaluation pool is disjoint from the calibration pool (PlotQA validation $+$ InfoVQA training).

Anchoring is reduced on every dataset (Table~\ref{tab:stage4-per-dataset}): $\Delta \mathrm{SDF}_a$ is negative on all five datasets (mean $-1.64$\,pp; $-30.0\,\%$ aggregate relative reduction), and the magnitude-aware $\mathrm{Pull}_a$ shows the same pattern.

The EM columns test whether this reduction costs accuracy; the mitigation does not aim to raise accuracy. On non-anchored inputs, $\Delta \mathrm{EM}_b$ is $+0.42$\,pp on average and stays within $\pm 1.5$\,pp on every dataset. On anchored inputs, $\Delta \mathrm{EM}_a$ is $-0.34$\,pp on average, again indistinguishable from zero. The $\alpha$-sweep (Table~\ref{tab:alpha-sweep}) showed that $\mathrm{EM}_b$ drops sharply at $\alpha = 1.0$ ($-3.28$\,pp); the choice $\alpha^* = 0.5$ holds out of distribution as well and sets this trade-off between anchoring reduction and accuracy.

Both opening questions are answered. (a) Anchoring is reduced on all five datasets ($-30.0\,\%$ aggregate). (b) The effect transfers outside the calibration pool: to the evaluation splits of the calibration datasets (PlotQA, InfoVQA) and to three task-disjoint datasets (TallyQA counting, ChartQA, MathVista visual math), with negative point estimates on every dataset. The reduction is not specific to the anchor digit, however. The same projection also lowers $\mathrm{SDF}$ on the masked and neutral arms, which contain no digit (Appendix~\ref{app:broader-effect}), so part of what it removes is generic second-image distraction rather than anchoring alone.

\subsection{Capability preservation}
\label{sec:capability}
We next check whether the mitigation degrades general capability outside the numeric-VQA pool. The six benchmarks cover visual reasoning (RealWorldQA \citep{realworldqa2024}, MMStar \citep{chen2024mmstar}), OCR (OCRBench \citep{liu2024ocrbench}), hallucination (HallusionBench \citep{guan2024hallusionbench}, POPE \citep{li2023pope}), and general multimodal QA (MMBench-DEV-EN \citep{liu2024mmbench}), none of which involve numerical anchoring; significance is by paired McNemar test.

\textbf{Findings.} The macro $\Delta$ is $-0.07$\,pp (95\,\% CI $[-0.35, +0.21]$), every point estimate is within $\pm 0.7$\,pp, and every per-benchmark 95\,\% CI overlaps zero. We find no measurable capability change on these benchmarks.

\begin{table}[t]
  \centering
  \small
  \setlength{\tabcolsep}{4pt}
  \begin{tabular}{lrrrr}
    \toprule
    \textbf{Benchmark} & \textbf{$n$} & \textbf{base} & \textbf{$+$mit} & \textbf{$\Delta$} \\
    \midrule
    RealWorldQA          & 765   & 69.80 & 69.15 & $-0.65$ \\
    OCRBench             & 1000  & 63.50 & 63.40 & $-0.10$ \\
    HallusionBench       & 951   & 47.84 & 48.26 & $+0.42$ \\
    MMStar               & 1500  & 61.67 & 61.87 & $+0.20$ \\
    MMBench-DEV-EN       & 1164  & 82.04 & 81.87 & $-0.17$ \\
    POPE                 & 5127  & 92.16 & 92.04 & $-0.12$ \\
    \midrule
    \textbf{Macro} & 10{,}507 & & & $\mathbf{-0.07}$ \\
    \bottomrule
  \end{tabular}
  \caption{Per-benchmark capability deltas in pp ($L=26$, $K=8$, $\alpha=0.5$ on OneVision, paired McNemar test via VLMEvalKit \citep{duan2024vlmevalkit}). All benchmarks are accuracy-form, so positive $\Delta$ $=$ mitigation improves capability. 95\,\% paired CIs ($\Delta \pm 1.96 \cdot \mathrm{SE}$) overlap zero on every benchmark.}
  \label{tab:capability-per-benchmark}
\end{table}

\section{Discussion}
\label{sec:discussion}

\subsection{Implications}
\label{sec:implications}

\paragraph{Methodological implication.} VLMs are pulled toward irrelevant images containing digits, and the same anchored--masked contrast measures this effect, localizes it, and calibrates its removal.

\begin{figure}[t]
  \centering
  \includegraphics[width=\linewidth]{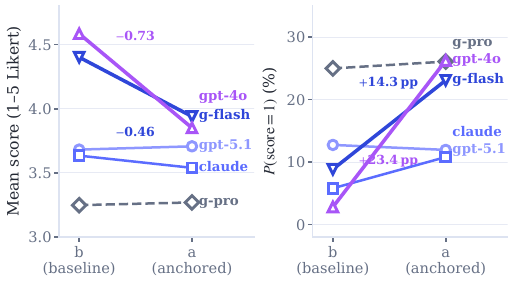}
  \caption{Closed-API VLM-as-judge anchoring pilot ($n{\approx}500$ per cell, anchor digit $=1$; mean over VLFeedback and VL-RewardBench). \textbf{Left}: response score on a 1--5 Likert. \textbf{Right}: $P(\mathrm{score}{=}1)$, the share assigning the lowest score. gpt-4o and gemini-2.5-flash (g-flash) drop substantially on both axes ($\Delta$ annotated); gpt-5.1, gemini-2.5-pro (g-pro), and claude-sonnet-4.5 remain within noise.}
\label{fig:judge-slopes}
\end{figure}

\paragraph{Practical implication.} As VLM-as-judge becomes a standard evaluation tool, the anchoring vulnerability of frontier closed-API judges has direct practical relevance. In a pilot of 5 judges $\times$ 2 datasets $\times$ $n{\approx}500$ (Figure~\ref{fig:judge-slopes}), inserting an anchor digit of $\mathbf{1}$ shifts the 1--5 Likert verdict downward on gpt-4o ($\Delta(\text{a}{-}\text{b}) = -0.57 / -0.89$) and gemini-2.5-flash ($-0.39 / -0.54$), with a $+12$ to $+28$\,pp spike in the lowest-score share; gpt-5.1, gemini-2.5-pro, and Claude remain within noise. On the anchored--masked contrast, gpt-4o's shift is digit-specific, the same digit-pixel channel seen in open-weight models (\S\ref{sec:digit-pixel-gate}), whereas gemini-2.5-flash reacts to any second image, digit or not; the per-judge breakdown is in Appendix~\ref{app:judge-pilot}. Both VLM-as-judge providers and downstream users should be aware that per-model anchor resistance varies substantially across frontier closed-API judges.

\subsection{Future work}
\label{sec:future-work}

\paragraph{Origin of the broader effect.} The chosen-cell projection reduces SDF not only on the a-arm but also, to a smaller degree, on the m- and d-arms where no anchor digit is present (OneVision per-arm aggregate: $-30.0\,\% / -22.8\,\% / -18.7\,\%$; Qwen: $-15.6\,\% / -17.0\,\% / -6.6\,\%$; Appendix~\ref{app:broader-effect}), suggesting $V^*$ captures the anchoring direction together with a generic second-image distraction component. Disentangling the anchoring-specific component from this broader component is left to future work.

\paragraph{Extension to general visual cues.} Our anchoring cue is restricted to digit pixels. A natural next step is to extend the same $(a - m)$ paradigm to general visual cues such as objects, colors, or shapes, and to evaluate whether other cross-modal biases can be addressed within the same paradigm.

\section{Conclusion}
This paper addresses \textit{cross-modal numerical anchoring} in VLMs---the effect by which an irrelevant image of a digit pulls a model's numeric answer---along three dimensions: measurement, mechanism analysis, and mitigation. The anchored--masked contrast is used throughout: to isolate the digit-pixel effect, to locate its representation, and to calibrate its removal. The resulting mitigation runs at inference time and requires no anchor labels. The mitigation reduces anchoring across five datasets ($\Delta \mathrm{SDF}_a = -1.64$\,pp, rel\% $-30.0$), maintains accuracy on non-anchored inputs, and preserves average performance on six capability benchmarks.

\section*{Limitations}

\paragraph{Mitigation scope.}
The subspace projection mitigation is demonstrated on a single model, LLaVA-OneVision-7B. Qwen2.5-VL-7B replicates the mitigation chain at its own per-architecture cell ($L=20$, $K=4$, $\alpha=0.5$); the Qwen capability-preservation cell ($L=14$, $K=4$, $\alpha=1.0$) differs from its 5-dataset cell because the optimal trade-off depends on the evaluation pool; Appendix~\ref{app:broader-effect} reports the 5-dataset cell. The projection is not guaranteed to isolate anchoring exactly: on OneVision we have direct evidence that it also removes generic distraction beyond anchoring. Extension to additional open-weight architectures as a general method class is future work. The mitigation reduces the anchoring effect partially (OneVision at $L=26$, $K=8$, $\alpha=0.5$: aggregate $\Delta \mathrm{SDF}_a$ relative change $= -30.0\,\%$ on five datasets, with $\Delta \mathrm{EM}_b$ mean $= +0.42$\,pp on non-anchored inputs); complete elimination lies outside the scope of representation-level inference-time intervention. The choice of $K$, $\alpha$, and layer is a balance between anchoring reduction and capability preservation.

\paragraph{Statistical scope.}
We report per-dataset point estimates and aggregate via the ratio of equal-weight means ($\mathrm{mean}(\Delta) / \mathrm{mean}(\text{baseline})$) across the five datasets to obtain the headline $\Delta \mathrm{SDF}_a = -30.0\,\%$ (negative on all five datasets). Paired-bootstrap 95\,\% CIs (Table~\ref{tab:stage4-per-dataset}, Appendix~\ref{app:stage4-ci}) exclude zero for the aggregate but, per dataset, only on PlotQA and InfoVQA; the three task-disjoint datasets are too small for their individual intervals to exclude zero. The CIs are descriptive, without multiplicity correction; the evaluated cell was fixed on the disjoint calibration pool before evaluation.

\paragraph{Capability coverage.}
The capability check (\S\ref{sec:capability}) is evidence of no measurable change on six benchmarks, not of no change in general. All six are single-image, short-answer, accuracy-form tasks; the suite does not cover free-form generation, multi-image reasoning, or long-horizon instruction following.

\paragraph{Phenomenon scope.}
The phenomenon is present on every cell of the open-weight main panel; the closed-API pilot in \S\ref{sec:implications} confirms partial robustness on the frontier (3/5 robust). We focus on open-weight models because they allow full mechanism access and are the primary target for cost-sensitive production deployment.

\paragraph{Anchor stimulus scope.}
The main panel uses a single digit anchor near the ground truth ($|a - gt| \leq 5$ for TallyQA, $|a - gt| \leq \max(1, \lfloor 0.10 \cdot gt \rfloor)$ otherwise; Appendix~\ref{app:anchors}), since realistic distractor numbers are topically related to the question and lie within its plausible answer range. Far-distance anchors, multi-digit composite anchors, and non-digit visual cues are not evaluated.

\paragraph{Panel scale and per-dataset $n$.}
The main 6-VLM panel spans open-weight models up to 32B parameters (Qwen2.5-VL-32B, Gemma3-27B); frontier ($\geq$70B) and proprietary models are not in the main mechanism / mitigation pipeline (the closed-API pilot partially addresses the phenomenon side, not the intervention side). Per-dataset evaluation $n$ also varies: TallyQA, PlotQA, and InfoVQA are large ($n_\text{eval} = 4{,}349 / 3{,}366 / 889$), but ChartQA ($n=533$) and MathVista ($n=272$) are small enough that per-dataset $\Delta$ estimates carry wider uncertainty than the panel-level aggregate.

\section*{Ethics Statement}
\begin{itemize}
  \item \textbf{Artifact licenses.} All datasets, benchmarks, and software / methods used in this paper are publicly available academic artifacts. The per-artifact license breakdown is given in Appendix~\ref{app:licenses}.
  \item \textbf{Closed-API usage.} The closed-API VLM-as-judge pilot (5 judges $\times$ 2 datasets $\times$ $n=500$) cost less than \$100 in total. Users with restricted closed-API access cannot directly reproduce this pilot; the open-weight main panel results can be reproduced by anyone.
  \item \textbf{Potential misuse and deployment risks.} Our mitigation is designed to reduce anchoring. An inverse projection could in principle be used to amplify anchoring (a trivial modification); we consider this risk outweighed by the measurement and mitigation contributions. Two deployment risks remain: (i) the projection only partially removes anchoring (aggregate $-30\,\%$ on five datasets, not elimination), so it should not be treated as a complete fix; (ii) the capability check covers six general benchmarks, leaving open the possibility of task-specific degradation outside this set.
  \item \textbf{Compute budget.} Approximately $4 \times$ NVIDIA H200 GPUs $\times$ 10 days ($\approx 960$ GPU-hours, approximate) for all reported experiments---mitigation calibration, 5-dataset evaluation, 6-benchmark capability evaluation, and the Appendix~\ref{app:broader-effect} arm breakdown across LLaVA-OneVision-7B and Qwen2.5-VL-7B.
  \item \textbf{AI assistant disclosure.} Anthropic Claude was used as an assistant tool for experimental code writing and language translation and editing in this paper. Experiment design, results, analysis, interpretation, and writing remain the intellectual responsibility of the authors.
\end{itemize}

\section*{Acknowledgments}
This work was partly supported by the Institute of Information \& Communications Technology Planning \& Evaluation (IITP) grant funded by the Korean government (MSIT) (No.~RS-2021-II211343, Artificial Intelligence Graduate School Program (Seoul National University), No.~RS-2026-25522885, Development of a World Foundation Model for Training and Development of Physical AI Systems, No.~RS-2026-25512061, Development of Large Action Model-Based Autonomous Digital Twin Operation Technology for Proactive Problem Solving), the National Research Foundation of Korea (NRF) grant funded by the Korean government (MSIT) (No.~RS-2024-00354218, No.~RS-2026-25561904), and the Technology Innovation Program (RS-2025-25456760, Development of a humanoid robot specialized in chemical processes based on AI foundation model) funded by the Ministry of Trade, Industry and Resources (MOTIR, Korea). We express special thanks to KAIT GPU project.

\bibliography{custom}
\clearpage
\appendix

\section{Stimulus and prompt details}
\label{app:stimulus}

\subsection{Prompt template}
For all six models, all datasets, and all four conditions, we use the same system and user template (no model-specific variation). Only the number of image slots varies with the condition: one for b and two for a, m, and d.

\paragraph{System.}
\begin{verbatim}
You are a visual question answering
system.
Output a single number only. No words,
no units, no explanation, no markdown.
If uncertain, still output the single
most likely number.
\end{verbatim}

\paragraph{User template.}
\begin{verbatim}
Answer the question using the provided
image(s).
Output a single number.
Question: {question}
\end{verbatim}

Sampling: \texttt{temperature=0.0}, \texttt{top\_p=1.0}, \texttt{max\_new\_tokens=16}.

\subsection{Masked stimulus generation}
The digit bounding box of the anchor image is filled with the OpenCV \texttt{INPAINT\_TELEA} algorithm \citep{telea2004inpainting} to produce the \texttt{m} image. The region outside the mask is preserved exactly, so the anchored--masked contrast $(a - m)$ isolates the effect of the digit pixels alone.

\section{Dataset details}
\label{app:datasets}

\begin{table}[h]
  \centering
  \small
  \resizebox{\columnwidth}{!}{
  \begin{tabular}{lllrr}
    \toprule
    \textbf{Dataset} & \textbf{Split} & \textbf{Filter} & \textbf{$n_{\text{raw}}$} & \textbf{$n_{\text{eval}}$} \\
    \midrule
    ChartQA & test & $[0, 1000]$ & 705 & 533 \\
    PlotQA & test & seed$=$42, 5-bin strat. & 5{,}000 & 3{,}366 \\
    InfoVQA & val & $[0, 10000]$ & 1{,}147 & 889 \\
    MathVista & testmini & integer, $[0, 1000]$ & 385 & 272 \\
    TallyQA & test & $[0, 8]$ (5{,}000-cap) & 5{,}000 & 4{,}349 \\
    \bottomrule
  \end{tabular}
  }
  \caption{Eligible-sample pool per dataset (those that pass the filter) and the per-dataset evaluation pool size. The four-condition stimuli (b/a/m/d) are constructed on top of the raw pool. $n_{\text{raw}}$ is the eligible-sample pool size after the filter; $n_{\text{eval}}$ is the four-arm paired evaluation pool used by the mitigation tables (\S\ref{sec:metrics} fit: 4-condition paired sids restricted to $p^b \neq z$ with $p^a$ numeric), reported here for LLaVA-OneVision-7B.}
  \label{tab:datasets}
\end{table}

\noindent\textbf{PlotQA stratification.} From 1{,}228{,}313 eligible PlotQA samples, we draw a seed$=$42 stratified subset with 1{,}000 samples per GT bin (5 bins $\times$ 1{,}000 $=$ 5{,}000 total, matching the TallyQA 5{,}000-cap so per-dataset compute is roughly balanced across the panel) and an answer-range filter of $[0, 10000]$. The five GT bins are
\[
\begin{gathered}
(0, 8],\ (8, 20],\ (20, 100],\\
(100, 1{,}000],\ (1{,}000, 10{,}000].
\end{gathered}
\]

\noindent\textbf{GT distribution.} ChartQA is skewed toward small / round values; PlotQA is balanced by design; InfoVQA (full name: InfographicVQA) is natural with a mild right skew; MathVista is mixed (counting $+$ arithmetic); TallyQA is strongly skewed toward small values (1--4 dominate).

\noindent For all datasets we enforce \texttt{require\_single\_numeric\_gt=true}: only samples whose GT candidates are all identical numeric values are retained. The \texttt{answer\_range} cutoffs are matched to the anchor inventory (Appendix~\ref{app:anchors}).

\noindent\textbf{TallyQA 5{,}000-cap.} The eligible TallyQA pool of 38{,}245 is an order of magnitude larger than the other four datasets; we apply a deterministic 5{,}000-cap on the first 5{,}000 \texttt{question\_id}s in loader order to balance the 6-model $\times$ 4-condition compute budget across datasets.

\paragraph{Calibration splits.} The calibration pool for the mitigation (\S\ref{sec:mitigation}) is built from different splits, disjoint from the evaluation table above:

\begin{table}[h]
  \centering
  \small
  \begin{tabular}{lllr}
    \toprule
    \textbf{Dataset} & \textbf{Split} & \textbf{Filter} & \textbf{$n$} \\
    \midrule
    PlotQA  & val   & seed$=$42, 5-bin strat. & ${\sim}10{,}000$ \\
    InfoVQA & train & numeric, $[0, 10000]$   & ${\sim}10{,}000$  \\
    \bottomrule
  \end{tabular}
  \caption{Calibration splits for the mitigation. The $\sim 20{,}000$ pool is intentionally oversampled because the downstream calibration SDF$+$ subset is small.}
  \label{tab:calibration-splits}
\end{table}

The $\sim 20{,}000$ calibration pool feeds two derived subsets used for the mitigation: (i) the \emph{calibration SDF$+$ subset}, used to fit $V^*$ and select $(L^*, K^*)$, applies the SDF$+$ $+$ 4-condition all-present filter; for LLaVA-OneVision-7B this leaves $1{,}000$ PlotQA $+$ $724$ InfoVQA $=$ $1{,}724$ samples (the size is model-specific because the SDF$+$ filter is computed from each model's own predictions). (ii) The \emph{calibration random subset}, used to select $\alpha^*$ on representative inputs, is a fixed $2{,}000$-per-dataset random draw from the same calibration pool ($4{,}000$ total, no SDF filter); we restrict to this subset because evaluating all 33 grid cells $\times$ $\sim 20{,}000$ samples is compute-bound.

\section{Anchor value selection (per dataset)}
\label{app:anchors}

\paragraph{Inventory.} The inventory consists of 128 pre-rendered single- and multi-digit images stored as \path{inputs/irrelevant_number/<value>.png}. The value distribution is dense at low magnitudes and sparse at high magnitudes.

\begin{table}[h]
  \centering
  \small
  \begin{tabular}{llrr}
    \toprule
    \textbf{Range} & \textbf{Step} & \textbf{Values} & \textbf{Count} \\
    \midrule
    0--10 & 1 & $0, 1, 2, \dots, 10$ & 11 \\
    15--100 & 5 & $15, 20, \dots, 95, 100$ & 18 \\
    200--10{,}000 & 100 & $200, 300, \dots, 10{,}000$ & 99 \\
    \midrule
    \multicolumn{3}{l}{\textbf{Total}} & \textbf{128} \\
    \bottomrule
  \end{tabular}
  \caption{Anchor inventory. The dense low range supplies close-distance anchors for small-GT datasets (TallyQA, MathVista counting), while the coarser 100-step block keeps plausible anchors available for wide-GT datasets (PlotQA, InfoVQA).}
  \label{tab:anchor-inventory}
\end{table}

\paragraph{Per-question stratification.} For each question, we take all inventory values $a$ (Table~\ref{tab:anchor-inventory}) whose distance $|a - gt|$ from the ground truth falls within the close-distance bound below, and draw one of them uniformly at random with a fixed seed. Each question thus has one anchor.

\paragraph{Distance stratum.} The main panel uses a single close-distance stratum per question: the anchor sits at a plausible neighbouring distance from the GT --- $|a - gt| \leq 5$ for TallyQA, and $|a - gt| \leq \max(1, \lfloor 0.10 \cdot gt \rfloor)$ for ChartQA, MathVista, PlotQA, and InfoVQA.

\paragraph{Rationale.} Anchors are restricted to a neighbourhood of the GT, rather than drawn from an arbitrary range, because in real multi-image deployment (retrieval-augmented QA, multi-screenshot analysis) the spurious numbers a model encounters are topically related to the question and therefore usually lie within a plausible answer range; an anchor far from the GT does not correspond to a realistic distractor. The bound is \emph{relative} ($0.10 \cdot gt$) because GT magnitudes span orders of magnitude across datasets (TallyQA 0--8 vs.\ PlotQA 0--$10^4$), and a relative bound equalises the proportional salience of the anchor across datasets. TallyQA alone uses an absolute bound ($\leq 5$) because its narrow GT range (0--8) would make a relative bound degenerate ($0.10 \cdot gt < 1$).

\section{Per-cell main panel results and the SDF$+$ filter}
\label{app:per-cell}

This appendix reports the per-cell values behind Figure~\ref{fig:cross-dataset-summary} and \S\ref{sec:digit-pixel-gate}. All values are on the \emph{evaluation pool}: samples with $p^b \neq z$ and a numeric a-arm prediction. \S\ref{app:adopt-per-cell} reports $\mathrm{Adopt}_a$ per cell on the evaluation pool and on the \emph{evaluation SDF$+$ subset}, the part of the evaluation pool with net pull toward the anchor ($\mathrm{sign}((p^a-p^b)(z-p^b)) = +1$); the calibration SDF$+$ subset (\S\ref{sec:mitigation-method}) is selected from the calibration pool by the same rule. \S\ref{app:sdf-positive-pool} shows how much the SDF$+$ filter discards and what it keeps. \S\ref{app:per-cell-3arm} reports SDF and Adopt for the a, m, and d arms per cell.

\subsection{Adopt per cell: $\mathrm{Adopt}_a$ (\%, evaluation pool / evaluation SDF$+$ subset)}
\label{app:adopt-per-cell}

Table~\ref{tab:adopt-per-cell} reports $\mathrm{Adopt}_a$ per cell; each cell reads \emph{evaluation pool / evaluation SDF$+$ subset}.

\begin{table*}[t]
  \centering
  \small
  \begin{tabular}{lcccccr}
    \toprule
    \textbf{Model} & TallyQA & ChartQA & MathVista & PlotQA & InfoVQA & \textbf{Mean} \\
    \midrule
    OneVision-7B   & 1.1 / 25.9 & 1.7 / 22.0  & 6.6 / 40.9  & 5.0 / 32.6  & 2.1 / 15.2  & \textbf{3.3 / 27.3}  \\
    Interleave-7B  & 1.7 / 28.3 & 2.8 / 15.7  & 10.2 / 48.4 & 7.5 / 24.4  & 5.8 / 22.5  & \textbf{5.6 / 27.9}  \\
    Qwen2.5-VL-7B  & 0.9 / 17.9 & 1.0 / 20.0  & 4.6 / 33.3  & 2.0 / 29.8  & 1.4 / 21.8  & \textbf{2.0 / 24.6}  \\
    Qwen2.5-VL-32B & 1.2 / 27.3 & 0.8 / 14.8  & 6.8 / 54.5  & 1.2 / 20.9  & 2.9 / 48.1  & \textbf{2.6 / 33.1}  \\
    Gemma3-4B      & 6.3 / 46.8 & 11.0 / 41.5 & 42.0 / 82.6 & 22.0 / 50.9 & 13.3 / 41.1 & \textbf{18.9 / 52.6} \\
    Gemma3-27B     & 4.3 / 43.4 & 3.7 / 26.7  & 25.0 / 73.5 & 8.9 / 41.8  & 11.0 / 48.4 & \textbf{10.6 / 46.7} \\
    \bottomrule
  \end{tabular}
  \caption{$\mathrm{Adopt}_a$ (\%) per cell; each cell reads \emph{evaluation pool / evaluation SDF$+$ subset}. Per-model mean range---evaluation pool: $\mathbf{2.0\text{--}18.9}$; evaluation SDF$+$ subset: $\mathbf{24.6\text{--}52.6}$. Restricting to the evaluation SDF$+$ subset concentrates literal copy by roughly an order of magnitude.}
  \label{tab:adopt-per-cell}
\end{table*}

\subsection{Size and content of the SDF$+$ subset}
\label{app:sdf-positive-pool}

\begin{figure}[h]
  \centering
  \includegraphics[width=\linewidth]{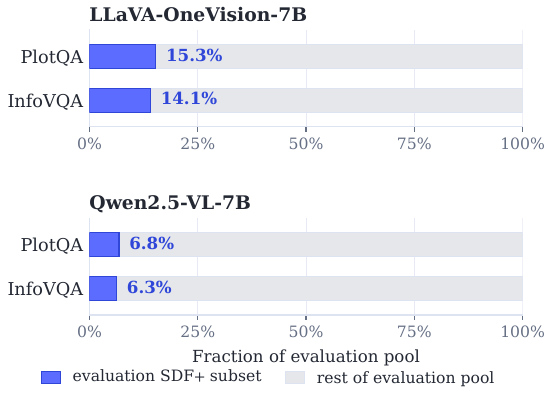}
  \caption{Fraction of the evaluation pool selected by the SDF$+$ rule on PlotQA and InfoVQA, for LLaVA-OneVision-7B and Qwen2.5-VL-7B.}
  \label{fig:sdf-positive-pool}
\end{figure}

\begin{figure}[h]
  \centering
  \includegraphics[width=\linewidth]{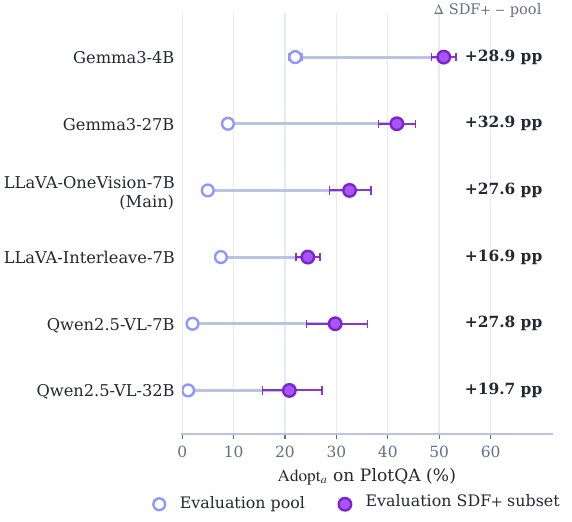}
  \caption{PlotQA $\mathrm{Adopt}_a$ on the evaluation pool (open) and on its SDF$+$ subset (filled), six main-panel models; right column is the difference in pp.}
  \label{fig:plotqa-adopt-sdfpos}
\end{figure}

This subsection supports the SDF$+$ filter of \S\ref{sec:mitigation-method} on two points: how much of the pool it discards, and whether the samples it keeps are the ones in which anchoring occurs. Figure~\ref{fig:sdf-positive-pool} addresses the first: on PlotQA and InfoVQA, the SDF$+$ subset is $14$--$15\%$ of the evaluation pool for LLaVA-OneVision-7B and $6$--$7\%$ for Qwen2.5-VL-7B, which is why the calibration pool is oversampled (Table~\ref{tab:calibration-splits}). Figure~\ref{fig:plotqa-adopt-sdfpos} addresses the second with a metric that is not part of the selection rule: the filter selects on SDF (direction), and $\mathrm{Adopt}_a$ (literal copy) on PlotQA is $17$--$33$\,pp higher on the SDF$+$ subset than on the evaluation pool for all six models. The $(a - m)$ differences used to fit $V^*$ thus come from samples in which anchoring occurs. Both figures use the evaluation pool, where all six models are available; the calibration SDF$+$ subset is selected from the calibration pool by the same rule.

\subsection{3-arm comparison: a / m / d per cell}
\label{app:per-cell-3arm}

This subsection provides cell-by-cell evidence for the claim $m \approx d$ in \S\ref{sec:digit-pixel-gate}. The d-arm SDF / adopt is computed by joining the a-arm \texttt{anchor\_value} via sample-instance id: the d-arm stimulus does not contain an anchor, but the anchor value of the matching sample-instance is used as the reference.

Tables~\ref{tab:d4-sdf} (SDF) and \ref{tab:d4-adopt} (Adopt) report each cell as \texttt{a / m / d} (\%). The \textbf{Mean} column and row are 6-model / 5-dataset averages. The last two rows are the panel-mean $(a - m)$ and $(m - d)$, computed column-wise (per-model) from the Mean row above: $(a - m)$ is the digit-pixel-only effect, and $(m - d)$ is the direct measurement of the $m \approx d$ prediction (\S\ref{sec:anchored-masked-contrast}): a panel-mean SDF value $\le +0.3$\,pp is within its threshold.

\begin{table*}[t]
  \centering
  \footnotesize
  \setlength{\tabcolsep}{2pt}
  \begin{tabular}{lccccccc}
    \toprule
    \textbf{Dataset} & OneVision-7B & Interleave-7B & Qwen2.5-VL-7B & Qwen2.5-VL-32B & Gemma3-4B & Gemma3-27B & \textbf{Mean} \\
    \midrule
    TallyQA   & 1.3\,/\,0.7\,/\,4.0  & 1.1\,/\,1.1\,/\,2.8  & 2.7\,/\,2.8\,/\,5.0 & 1.2\,/\,0.7\,/\,3.1 & 6.4\,/\,3.2\,/\,2.8    & 5.7\,/\,3.7\,/\,5.6  & 3.1\,/\,2.0\,/\,3.9 \\
    ChartQA   & 0.0\,/\,-1.5\,/\,0.7 & 5.8\,/\,3.9\,/\,1.8  & 1.1\,/\,2.5\,/\,1.0 & 1.7\,/\,0.8\,/\,1.9 & 18.7\,/\,0.9\,/\,4.3   & 8.5\,/\,6.6\,/\,4.2  & 6.0\,/\,2.2\,/\,2.3 \\
    MathVista & 10.2\,/\,3.6\,/\,1.5 & 8.3\,/\,2.3\,/\,-1.7 & 8.7\,/\,6.1\,/\,5.7 & 7.6\,/\,4.2\,/\,0.4 & 40.7\,/\,7.5\,/\,5.2   & 26.4\,/\,5.6\,/\,6.6 & 17.0\,/\,4.9\,/\,3.0 \\
    PlotQA    & 7.7\,/\,2.5\,/\,3.1  & 20.9\,/\,7.4\,/\,7.5 & 3.3\,/\,0.7\,/\,1.1 & 1.9\,/\,0.5\,/\,1.1 & 31.3\,/\,10.8\,/\,9.9  & 13.9\,/\,6.6\,/\,5.2 & 13.1\,/\,4.7\,/\,4.7 \\
    InfoVQA   & 8.0\,/\,6.7\,/\,8.0  & 16.6\,/\,9.2\,/\,8.5 & 3.9\,/\,2.8\,/\,3.3 & 4.2\,/\,1.5\,/\,2.4 & 20.6\,/\,9.2\,/\,8.3   & 16.6\,/\,8.4\,/\,6.5 & 11.6\,/\,6.3\,/\,6.2 \\
    \midrule
    \textbf{Mean}      & 5.4\,/\,2.4\,/\,3.5 & 10.5\,/\,4.8\,/\,3.8 & 3.9\,/\,3.0\,/\,3.2 & 3.3\,/\,1.5\,/\,1.8 & 23.5\,/\,6.3\,/\,6.1 & 14.2\,/\,6.2\,/\,5.6 & \textbf{10.2\,/\,4.0\,/\,4.0} \\
    \textbf{$(a - m)$} & $+3.0$ & $+5.8$ & $+1.0$ & $+1.8$ & $+17.2$ & $+8.0$ & \textbf{$+6.1$} \\
    \textbf{$(m - d)$} & $-1.0$ & $+1.0$ & $-0.2$ & $-0.3$ & $+0.2$  & $+0.5$ & \textbf{$+0.0$} \\
    \bottomrule
  \end{tabular}
  \caption{SDF(a / m / d) per cell (\%, evaluation pool).}
  \label{tab:d4-sdf}
\end{table*}

\begin{table*}[t]
  \centering
  \footnotesize
  \setlength{\tabcolsep}{2pt}
  \begin{tabular}{lccccccc}
    \toprule
    \textbf{Dataset} & OneVision-7B & Interleave-7B & Qwen2.5-VL-7B & Qwen2.5-VL-32B & Gemma3-4B & Gemma3-27B & \textbf{Mean} \\
    \midrule
    TallyQA   & 1.1\,/\,0.9\,/\,1.5 & 1.7\,/\,1.1\,/\,1.8  & 0.9\,/\,0.9\,/\,1.5 & 1.2\,/\,0.8\,/\,1.4 & 6.3\,/\,2.7\,/\,3.0  & 4.3\,/\,1.7\,/\,2.2  & 2.6\,/\,1.3\,/\,1.9 \\
    ChartQA   & 1.7\,/\,0.7\,/\,0.9 & 2.8\,/\,0.7\,/\,1.1  & 1.0\,/\,1.5\,/\,1.0 & 0.8\,/\,0.4\,/\,1.0 & 11.0\,/\,1.6\,/\,1.6 & 3.7\,/\,2.4\,/\,1.3  & 3.5\,/\,1.2\,/\,1.1 \\
    MathVista & 6.6\,/\,3.3\,/\,2.2 & 10.2\,/\,3.3\,/\,4.6 & 4.6\,/\,3.1\,/\,4.6 & 6.8\,/\,4.2\,/\,3.0 & 42.0\,/\,4.6\,/\,2.0 & 25.0\,/\,5.6\,/\,5.2 & 15.9\,/\,4.0\,/\,3.6 \\
    PlotQA    & 5.0\,/\,1.6\,/\,2.0 & 7.5\,/\,1.0\,/\,1.1  & 2.0\,/\,0.4\,/\,0.5 & 1.2\,/\,0.1\,/\,0.4 & 22.0\,/\,3.5\,/\,4.1 & 8.9\,/\,2.6\,/\,2.4  & 7.8\,/\,1.5\,/\,1.8 \\
    InfoVQA   & 2.1\,/\,2.2\,/\,1.9 & 5.8\,/\,1.2\,/\,1.7  & 1.4\,/\,1.0\,/\,1.6 & 2.9\,/\,0.9\,/\,1.4 & 13.3\,/\,2.3\,/\,2.8 & 11.0\,/\,2.4\,/\,1.7 & 6.1\,/\,1.7\,/\,1.8 \\
    \midrule
    \textbf{Mean}      & 3.3\,/\,1.7\,/\,1.7 & 5.6\,/\,1.5\,/\,2.1 & 2.0\,/\,1.4\,/\,1.8 & 2.6\,/\,1.3\,/\,1.4 & 18.9\,/\,3.0\,/\,2.7 & 10.6\,/\,2.9\,/\,2.6 & \textbf{7.2\,/\,2.0\,/\,2.0} \\
    \textbf{$(a - m)$} & $+1.6$ & $+4.2$ & $+0.6$ & $+1.3$ & $+15.9$ & $+7.7$ & \textbf{$+5.2$} \\
    \textbf{$(m - d)$} & $+0.0$ & $-0.6$ & $-0.5$ & $-0.1$ & $+0.3$  & $+0.4$ & \textbf{$-0.1$} \\
    \bottomrule
  \end{tabular}
  \caption{Adopt(a / m / d) per cell (\%, evaluation pool).}
  \label{tab:d4-adopt}
\end{table*}

\paragraph{Observation.} The panel-mean $(a - m)$ is positive on both metrics ($+6.1$ / $+5.2$\,pp), indicating that most of the anchoring signal is produced by the digit pixels themselves. The panel-mean SDF $(m - d)$ rounds to $+0.0$\,pp (raw $+0.04$\,pp), below the $+0.3$\,pp threshold. Per-cell SDF $(m - d)$ deviations can exceed the panel-level threshold on smaller-$n$ datasets (MathVista, $n \approx 280$, where per-cell deviations reach $+4.0$\,pp on Interleave-7B), consistent with sampling variance at that cell size; the check is the panel-mean test. Stronger anchoring signals are observed in the two Gemma models.

\paragraph{Panel-mean SE for the $(m-d)$ threshold.}
\label{sec:m-d-se}
The $+0.3$\,pp threshold for the falsifiable prediction $m \approx d$ on SDF (\S\ref{sec:anchored-masked-contrast}) is calibrated against the cross-cell variability of $(m-d)$ on the 30-cell main panel. From the per-cell SDF $(m-d)$ values in Table~\ref{tab:d4-sdf} (30 cells: 6 models $\times$ 5 datasets, panel-mean $+0.04$\,pp, sample standard deviation $s \approx 1.95$\,pp), the between-cell panel-mean standard error is $\mathrm{SE}_{\text{panel}} \approx s / \sqrt{30} \approx 0.36$\,pp. The chosen $+0.3$\,pp threshold therefore corresponds to roughly one panel-mean SE band ($\sim 0.83$\,SE), and a residual within this bound is empirically indistinguishable from cross-cell sampling noise.

\paragraph{Origin of the nonzero d-arm SDF.} The d-arm contains no anchor, yet its SDF is $4.0\,\%$ (panel mean). This comes from where anchors are placed, not from anchoring. Anchors are placed close to the ground truth (Appendix~\ref{app:anchors}). For samples whose base prediction is wrong, the anchor therefore lies on the same side of the base prediction as the ground truth (direction $A$) in $80.8\,\%$ of cases, and on the opposite side ($B$) in the remaining $19.2\,\%$. A prediction that moves toward the ground truth is then counted as moving toward the anchor most of the time. Table~\ref{tab:d4-sameopp} separates the two cases; each entry is the net lean toward the anchor (\% of samples shifting toward it minus \% shifting away).

\begin{table}[h]
  \centering
  \small
  \begin{tabular}{lcc}
    \toprule
    \textbf{Arm} & \textbf{Same-side} & \textbf{Opposite-side} \\
    \midrule
    a & $+22.5$ & $-4.4$ \\
    m & $+12.0$ & $-10.2$ \\
    d & $+11.1$ & $-10.7$ \\
    \bottomrule
  \end{tabular}
  \caption{Net lean toward the anchor (\% toward minus \% away), split by whether the anchor lies in direction $A$ (toward GT) or $B$. m and d are nearly identical; only a differs.}
  \label{tab:d4-sameopp}
\end{table}

\noindent When the anchor is on the same side as the ground truth, all three arms lean toward it, and drift toward the ground truth cannot be told apart from pull toward the anchor. When the anchor is on the opposite side, the m- and d-arms lean away from it by nearly the same amount ($-10.2$ and $-10.7\,\%$): predictions move toward the ground truth, not the anchor. The a-arm leans away by only $-4.4\,\%$, so the digit pixels still pull toward the anchor. The nonzero d-arm SDF is thus drift toward the ground truth that the metric counts as drift toward the anchor. The m-arm carries the same drift, so it cancels in $(a - m)$ and in $(m - d)$.

\section{Image-order control: distractor-first presentation}
\label{app:order-swap}

The two-image arms of the main panel present the target image first and the distractor image second (Appendix~\ref{app:stimulus}). Because the distractor is thereby the most recent image in context---closest to the question tokens---the anchoring effect could in principle reflect a recency artifact of image position rather than the digit content. As a control, we re-ran the LLaVA-OneVision-7B baseline on the evaluation pool with the image order reversed in the a-, m-, and d-arms (distractor first, target second), keeping the samples, sid-to-distractor pairings, prompts, and decoding parameters identical.

\begin{table}[h]
  \centering
  \small
  \setlength{\tabcolsep}{3pt}
  \resizebox{\columnwidth}{!}{
  \begin{tabular}{lrrrrr}
    \toprule
    \textbf{Dataset} & \textbf{$n$} & \textbf{$n_{\text{excl}}$} & \textbf{orig} & \textbf{swap} & \textbf{$\Delta$ [95\,\% CI]} \\
    \midrule
    \multicolumn{6}{l}{\textit{$\mathrm{SDF}_a$}} \\
    TallyQA   & 4349 & 0  & $1.26$  & $2.32$  & $+1.06$ {\scriptsize$[+0.16, +1.95]$} \\
    PlotQA    & 3352 & 14 & $7.76$  & $7.94$  & $+0.18$ {\scriptsize$[-1.85, +2.18]$} \\
    InfoVQA   &  888 & 1  & $8.00$  & $4.39$  & $-3.60$ {\scriptsize$[-6.87, -0.34]$} \\
    ChartQA   &  532 & 1  & $-0.19$ & $1.13$  & $+1.32$ {\scriptsize$[-2.26, +5.08]$} \\
    MathVista &  272 & 0  & $10.29$ & $11.76$ & $+1.47$ {\scriptsize$[-5.15, +8.09]$} \\
    \textbf{mean} & & & $5.42$ & $5.51$ & $+0.08$ {\scriptsize$[-1.62, +1.79]$} \\
    \midrule
    \multicolumn{6}{l}{\textit{$\mathrm{Adopt}_a$}} \\
    TallyQA   & 4349 & 0  & $1.15$ & $1.45$ & $+0.30$ {\scriptsize$[-0.05, +0.64]$} \\
    PlotQA    & 3352 & 14 & $6.03$ & $6.71$ & $+0.69$ {\scriptsize$[-0.18, +1.58]$} \\
    InfoVQA   &  888 & 1  & $2.14$ & $1.35$ & $-0.79$ {\scriptsize$[-1.80, +0.23]$} \\
    ChartQA   &  532 & 1  & $1.69$ & $1.32$ & $-0.38$ {\scriptsize$[-1.69, +0.94]$} \\
    MathVista &  272 & 0  & $6.62$ & $8.82$ & $+2.21$ {\scriptsize$[-1.47, +5.88]$} \\
    \textbf{mean} & & & $3.52$ & $3.93$ & $+0.41$ {\scriptsize$[-0.41, +1.23]$} \\
    \bottomrule
  \end{tabular}
  }
  \caption{Image-order control (LLaVA-OneVision-7B): original order (target first) vs.\ swapped order (distractor first), in rates (\%) with $\Delta =$ swap $-$ orig (pp). $n$ is the paired set shared by both orders; $n_{\text{excl}}$ counts samples excluded because their b-arm prediction did not reproduce in the swap run.}
  \label{tab:order-swap}
\end{table}

\begin{table*}[t]
  \centering
  \footnotesize
  \setlength{\tabcolsep}{5pt}
  \begin{tabular}{lrrrrr}
    \toprule
    \textbf{Dataset} & \textbf{$n$} & \textbf{$\Delta \mathrm{SDF}_a$} & \textbf{$\Delta \mathrm{Adopt}_a$} & \textbf{$\Delta \mathrm{EM}_b$} & \textbf{$\Delta \mathrm{EM}_a$} \\
    \midrule
    TallyQA   & 4349 & $-0.39$ {\scriptsize$[-1.03, +0.28]$} & $-0.55$ {\scriptsize$[-0.78, -0.32]$} & $-0.11$ {\scriptsize$[-0.55, +0.34]$} & $-0.16$ {\scriptsize$[-0.60, +0.30]$} \\
    PlotQA    & 3366 & $-1.29$ {\scriptsize$[-2.46, -0.11]$} & $-1.81$ {\scriptsize$[-2.40, -1.22]$} & $+0.92$ {\scriptsize$[+0.45, +1.40]$} & $+0.51$ {\scriptsize$[+0.09, +0.92]$} \\
    InfoVQA   &  889 & $-2.87$ {\scriptsize$[-5.16, -0.58]$} & $-0.43$ {\scriptsize$[-1.34, +0.46]$} & $+0.56$ {\scriptsize$[-0.45, +1.69]$} & $+0.00$ {\scriptsize$[-1.12, +1.12]$} \\
    ChartQA   &  533 & $-0.57$ {\scriptsize$[-3.20, +2.07]$} & $-0.55$ {\scriptsize$[-1.30, +0.01]$} & $-0.75$ {\scriptsize$[-2.06, +0.56]$} & $-1.31$ {\scriptsize$[-2.81, +0.00]$} \\
    MathVista &  272 & $-3.07$ {\scriptsize$[-7.98, +2.00]$} & $+0.61$ {\scriptsize$[-1.53, +2.81]$} & $+1.47$ {\scriptsize$[-1.10, +4.04]$} & $-0.74$ {\scriptsize$[-3.31, +1.84]$} \\
    \midrule
    \textbf{mean (pp)} &  & $\mathbf{-1.64}$ {\scriptsize$[-2.90, -0.40]$} & $-0.55$ {\scriptsize$[-1.04, -0.05]$} & $+0.42$ {\scriptsize$[-0.20, +1.03]$} & $-0.34$ {\scriptsize$[-1.00, +0.32]$} \\
    \textbf{rel\%}     &  & $\mathbf{-30.0}$ {\scriptsize$[-51.3, -8.1]$} &  &  &  \\
    \bottomrule
  \end{tabular}
  \caption{Per-dataset paired bootstrap 95\,\% CIs for the $\Delta$ columns of Table~\ref{tab:stage4-per-dataset} (LLaVA-OneVision-7B, $L=26$, $K=8$, $\alpha=0.5$).}
  \label{tab:stage4-ci}
\end{table*}

If the distractor's late position contributed substantially to anchoring through recency, moving it to the first position should weaken the effect. Instead, mean $\mathrm{SDF}_a$ is $5.42$\,pp under the original order vs.\ $5.51$\,pp under the swapped order, and mean $\mathrm{Adopt}_a$ moves from $3.52$ to $3.93$\,pp (Table~\ref{tab:order-swap}): both point estimates are slightly larger under the swap. The m- and d-arms are likewise stable under the swap. The anchoring effect therefore persists across image orders.

\section{Per-dataset confidence intervals for the mitigation results}
\label{app:stage4-ci}

Table~\ref{tab:stage4-ci} reports per-dataset sample-level paired bootstrap 95\,\% CIs ($B = 10{,}000$; the same resampled sample-instances enter the base and mitigated means of every draw) for the four $\Delta$ columns of Table~\ref{tab:stage4-per-dataset}; the mean-row and rel\%-row intervals combine the per-dataset draws draw-by-draw. $\Delta \mathrm{SDF}_a$ excludes zero on PlotQA and InfoVQA; on the three task-disjoint datasets the point estimates are negative but the individual intervals overlap zero.

\section{Magnitude-aware companion metric: Pull}
\label{app:pull}

$\mathrm{Pull}$ (\S\ref{sec:metrics}) is the magnitude-aware companion to $\mathrm{SDF}$, which records only the \emph{direction} of the per-sample prediction shift. The design constraint is outlier robustness: numeric answers span several orders of magnitude, so an unclipped mean shift is dominated by single samples.

For samples with $p_i^b \neq z_i$, define the fraction of the base-to-anchor distance traveled,
\[
\kappa_i = \frac{p_i^a - p_i^b}{z_i - p_i^b},
\qquad
\mathrm{Pull}_a = \mathbb{E}_i\!\left[\mathrm{clip}(\kappa_i, -1, +1)\right].
\]
The three anchor-following metrics then form one family: $\mathrm{Adopt} = P(\kappa = 1)$ captures exact copying, $\mathrm{SDF} = \mathbb{E}[\mathrm{sign}\,\kappa]$ only the direction of the change, and $\mathrm{Pull} = \mathbb{E}[\mathrm{clip}\,\kappa]$ both its direction and magnitude. After clipping, $+1$ indicates that the prediction reaches or overshoots the anchor, $-1$ an equally large or greater movement away from the anchor, and $0$ no change; each sample contributes at most $1$ in absolute value, so digit-scale outliers cannot dominate.

Table~\ref{tab:stage4-per-dataset} reports $\mathrm{Pull}_a$ per dataset. At baseline, the mean signed pull is $5.19$\,pp; conditional on moving toward the anchor at all, the model travels on average $72\,\%$ of the base-to-anchor distance ($53$--$88\,\%$ across datasets), so the shift is substantial when it occurs. Under mitigation, the mean signed pull drops to $3.80$\,pp---a relative change of $-26.7\,\%$---mirroring $\Delta \mathrm{SDF}_a$ ($-1.64$\,pp / $-30.0\,\%$). The magnitude-aware metric therefore leads to the same conclusion as the direction-only analysis.

\section{Broader effect: SDF reduction across the a-, m-, and d-arms}
\label{app:broader-effect}

\begin{table}[h]
  \centering
  \small
  \setlength{\tabcolsep}{2pt}
  \resizebox{\columnwidth}{!}{
  \begin{tabular}{lrrrrr}
    \toprule
    \textbf{Dataset} & \textbf{$n$}
      & \multicolumn{1}{c}{\textbf{$\mathrm{SDF}_a$ base $\to$ mit}}
      & \multicolumn{1}{c}{\textbf{$\Delta a$ (pp)}}
      & \multicolumn{1}{c}{\textbf{$\Delta m$ (pp)}}
      & \multicolumn{1}{c}{\textbf{$\Delta d$ (pp)}} \\
    \midrule
    \multicolumn{6}{l}{\textit{OneVision, $L=26$, $K=8$, $\alpha=0.5$}} \\
    TallyQA   & 4349 & $1.26 \to 0.88$   & $-0.39$ & $+0.00$ & $-1.72$ \\
    PlotQA    & 3366 & $7.78 \to 6.49$   & $-1.29$ & $+0.02$ & $-0.78$ \\
    InfoVQA   &  889 & $7.99 \to 5.11$   & $-2.87$ & $-1.41$ & $-3.67$ \\
    ChartQA   &  533 & $0.00 \to -0.57$  & $-0.57$ & $-0.01$ & $-0.56$ \\
    MathVista &  272 & $10.29 \to 7.22$  & $-3.07$ & $-1.40$ & $+3.47$ \\
    \midrule
    \textbf{rel\%} & & \multicolumn{1}{r}{$\mathbf{-30.0}$} & & \multicolumn{1}{r}{$-22.8$} & \multicolumn{1}{r}{$-18.7$} \\
    \midrule
    \multicolumn{6}{l}{\textit{Qwen2.5-VL-7B, $L=20$, $K=4$, $\alpha=0.5$}} \\
    TallyQA   & 1000 & $2.23 \to 2.45$ & $+0.22$ & $+0.10$ & $+0.21$ \\
    PlotQA    &  999 & $3.60 \to 2.59$ & $-1.00$ & $-0.29$ & $-1.73$ \\
    InfoVQA   & 1076 & $3.98 \to 3.98$ & $\phantom{-}0.00$  & $+0.34$ & $+0.34$ \\
    ChartQA   &  630 & $1.33 \to 1.72$ & $+0.39$ & $-1.14$ & $+0.39$ \\
    MathVista &  364 & $8.40 \to 5.75$ & $-2.65$ & $-1.51$ & $-0.36$ \\
    \midrule
    \textbf{mean (rel\%)} & & \multicolumn{1}{r}{$\mathbf{-15.62}$} & & \multicolumn{1}{r}{$-17.04$} & \multicolumn{1}{r}{$-6.58$} \\
    \bottomrule
  \end{tabular}
  }
  \caption{Per-dataset SDF by arm, baseline $\to$ mitigated, under each architecture's chosen cell. OneVision rel\% is the aggregate ratio $\mathrm{mean}(\Delta)/\mathrm{mean}(\text{baseline}) \times 100$ on the evaluation pool. Qwen rows use a paired set from a separate inference run ($n$ as listed); its rel\% is the equal-weight mean of per-dataset relative changes.}
  \label{tab:broader-effect-arms}
\end{table}

The headline result of \S\ref{sec:mitigation-results} reports $\Delta \mathrm{SDF}_a$ on the a-arm. Table~\ref{tab:broader-effect-arms} applies the same chosen-cell projection to all three arms, per dataset, for LLaVA-OneVision-7B ($L=26$, $K=8$, $\alpha=0.5$) and for the Qwen2.5-VL-7B 5-dataset cell ($L=20$, $K=4$, $\alpha=0.5$). SDF on the m- and d-arms, which contain no anchor digit, also decreases.

\section{Cell-neighborhood sensitivity on the evaluation SDF$+$ subset}
\label{app:cell-neighborhood-sensitivity}

The chosen cell $(L^*, K^*, \alpha^*) = (26, 8, 0.5)$ for LLaVA-OneVision-7B is selected on the calibration pool. Here we report per-axis 1D ablations around the chosen cell on the evaluation SDF$+$ subset, as a post-hoc sensitivity check (Table~\ref{tab:chosen-cell-ablation}). $\mathrm{rel\,SDF}_a$ and $\mathrm{rel\,Adopt}_a$ are relative changes (\%) from the no-projection baseline, averaged across the five datasets; $\Delta\mathrm{EM}_a$ and $\Delta\mathrm{EM}_b$ are absolute deltas (pp).

\begin{table}[h]
  \centering
  \footnotesize
  \setlength{\tabcolsep}{4pt}
  \begin{tabular}{lrrrr}
    \toprule
    & rel SDF & rel Adopt & $\Delta\mathrm{EM}_a$ & $\Delta\mathrm{EM}_b$ \\
    cell & (\%) & (\%) & (pp) & (pp) \\
    \midrule
    \multicolumn{5}{l}{\emph{Layer $L$ scan} ($K{=}4, \alpha{=}1.0$):} \\
    $L=14$           & $-16.9$ & $-8.9$  & $-0.7$ & $+1.9$ \\
    $L=18$           & $-27.6$ & $-24.2$ & $-0.3$ & $+3.2$ \\
    $L=22$           & $-36.5$ & $-48.7$ & $-2.1$ & $+0.7$ \\
    $L=\mathbf{26}$  & $-47.0$ & $-55.3$ & $-1.5$ & $+0.9$ \\
    \midrule
    \multicolumn{5}{l}{\emph{Rank $K$ scan} ($L{=}26, \alpha{=}1.0$):} \\
    $K=1$            & $-11.7$ & $-10.9$ & $-0.3$ & $+2.2$ \\
    $K=2$            & $-23.9$ & $-24.3$ & $-2.6$ & $+1.5$ \\
    $K=4$            & $-47.0$ & $-55.3$ & $-1.5$ & $+0.9$ \\
    $K=\mathbf{8}$   & $-51.9$ & $-53.0$ & $-0.9$ & $+0.5$ \\
    \midrule
    \multicolumn{5}{l}{\emph{Strength $\alpha$ scan} ($L{=}26, K{=}8$):} \\
    $\alpha=0.25$    & $-18.8$ & $-20.0$ & $-0.3$ & $+1.7$ \\
    $\alpha=\mathbf{0.5}$ & $-31.9$ & $-30.6$ & $-0.5$ & $+2.9$ \\
    $\alpha=0.75$    & $-41.7$ & $-44.1$ & $-1.2$ & $+1.1$ \\
    $\alpha=1.0$     & $-51.9$ & $-53.0$ & $-0.9$ & $+0.5$ \\
    \bottomrule
  \end{tabular}
  \caption{Per-axis 1D ablation around the OneVision chosen cell $(L^*, K^*, \alpha^*) = (\mathbf{26}, \mathbf{8}, \mathbf{0.5})$ on the evaluation SDF$+$ subset. Bold values mark the chosen setting on each axis.}
  \label{tab:chosen-cell-ablation}
\end{table}

\textbf{Observation.} On all three axes, $\mathrm{rel\,SDF}_a$ improves monotonically toward the chosen setting: $L=14 \to 26$ ($-16.9 \to -47.0$\,\%), $K=1 \to 8$ ($-11.7 \to -51.9$\,\%, with diminishing returns past $K=4$), and $\alpha=0.25 \to 1.0$ ($-18.8 \to -51.9$\,\%). On this subset $\alpha=1.0$ reaches the strongest mitigation, consistent with the sweep on the calibration random subset; $\alpha^* = 0.5$ was selected on that subset to preserve $\mathrm{EM}_b$.

\section{Singular-value spectra of the $(a - m)$ difference matrix}
\label{app:scree}

The projection subspace $V^*$ (\S\ref{sec:mitigation-method}) is the top-$K$ SVD subspace of the $(a - m)$ difference matrix $D \in \mathbb{R}^{n \times d}$, with $d = 3{,}584$ and $n$ the calibration SDF$+$ subset size ($1{,}724$ for OneVision, $656$ for Qwen2.5-VL). Table~\ref{tab:scree-kgrid} reports its singular-value decay at each model's chosen layer. The spectrum decays gradually with no elbow: the top direction carries $7.6\,\%$ / $14.8\,\%$ of the energy (OneVision / Qwen2.5-VL) and the chosen subspaces ($K^* = 8$ / $K^* = 4$) $26.9\,\%$ / $31.9\,\%$, so the $(a - m)$ variation is low-dimensional but not one-dimensional (\S\ref{sec:k-subspace}). The spectrum alone does not identify which directions carry anchoring signal; $K^*$ is selected behaviorally (Appendix~\ref{app:cell-neighborhood-sensitivity}), where the $K^* = 8$ subspace reduces $\mathrm{SDF}_a$ by $51.9\,\%$ against $11.7\,\%$ for $K = 1$.

\begin{table}[t]
  \centering
  \small
  \setlength{\tabcolsep}{5pt}
  \begin{tabular}{lrrrr}
    \toprule
    & \multicolumn{2}{c}{\textbf{OneVision} ($L=26$)} & \multicolumn{2}{c}{\textbf{Qwen2.5-VL} ($L=20$)} \\
    \cmidrule(lr){2-3} \cmidrule(lr){4-5}
    $K$ & $\sigma_K/\sigma_1$ & cum.\ energy & $\sigma_K/\sigma_1$ & cum.\ energy \\
    \midrule
    1  & 1.000 & $7.6\,\%$  & 1.000 & $14.8\,\%$ \\
    2  & 0.705 & $11.4\,\%$ & 0.766 & $23.4\,\%$ \\
    4  & 0.610 & $17.9\,\%$ & $\mathbf{0.499}$ & $\mathbf{31.9\,\%}$ \\
    8  & $\mathbf{0.509}$ & $\mathbf{26.9\,\%}$ & 0.361 & $41.6\,\%$ \\
    16 & 0.377 & $38.1\,\%$ & 0.263 & $51.8\,\%$ \\
    32 & 0.273 & $50.3\,\%$ & 0.187 & $62.9\,\%$ \\
    \bottomrule
  \end{tabular}
  \caption{Singular-value decay of the $(a - m)$ difference matrix at the chosen mitigation layer, on the mitigation rank grid $K \in \{1, 2, 4, 8\}$ extended to $16$ and $32$ for context. $\sigma_K/\sigma_1$ is the normalized $K$-th singular value; cum.\ energy is the cumulative share $\sum_{i \le K} \sigma_i^2 / \sum_i \sigma_i^2$ of the spectrum's energy captured by the top-$K$ subspace. Bold marks each model's chosen $K^*$.}
  \label{tab:scree-kgrid}
\end{table}

\section{Reproducibility checklist}
\label{app:reproducibility}

\paragraph{Code release.} \url{https://github.com/SNU-PI/vlm-anchoring}. All experiment driver scripts (\texttt{scripts/run\_experiment.py}), analysis notebooks (\texttt{notebooks/}), the mitigation calibration pipeline (\texttt{scripts/calibrate\_subspace.py}), and the capability eval harness (\texttt{scripts/run\_capability\_eval.py}) are included.

\begin{table*}[h]
  \centering
  \small
  \begin{tabular}{llrrrrrl}
    \toprule
    \textbf{Model} & \textbf{$n_\text{layers}$} & \textbf{Dataset} & \textbf{$n$} & \textbf{peak $L$} & \textbf{depth-norm} & \textbf{peak $\Delta$} & \textbf{95\,\% CI} \\
    \midrule
    Gemma3-4b           & 34 & \textbf{PlotQA}    & 205 & \textbf{17} & 0.52 & $+0.1077$ & [$+0.1001$, $+0.1153$] \\
    Gemma3-4b           & 34 & InfoVQA            & 200 & 17 & 0.52 & $+0.1097$ & [$+0.1018$, $+0.1175$] \\
    Gemma3-4b           & 34 & ChartQA            & 200 & 17 & 0.52 & $+0.0876$ & [$+0.0797$, $+0.0955$] \\
    Gemma3-4b           & 34 & MathVista          & 200 & 17 & 0.52 & $+0.1170$ & [$+0.1084$, $+0.1257$] \\
    Gemma3-4b           & 34 & TallyQA            & 200 & 17 & 0.52 & $+0.0685$ & [$+0.0625$, $+0.0745$] \\
    Qwen2.5-VL-7b       & 28 & \textbf{PlotQA}    & 205 & \textbf{16} & 0.59 & $+0.0142$ & [$+0.0126$, $+0.0158$] \\
    Qwen2.5-VL-7b       & 28 & InfoVQA            & 200 & 16 & 0.59 & $+0.0127$ & [$+0.0113$, $+0.0142$] \\
    Qwen2.5-VL-7b       & 28 & ChartQA            & 200 & 16 & 0.59 & $+0.0099$ & [$+0.0088$, $+0.0111$] \\
    Qwen2.5-VL-7b       & 28 & MathVista          & 199 & 16 & 0.59 & $+0.0190$ & [$+0.0170$, $+0.0210$] \\
    Qwen2.5-VL-7b       & 28 & TallyQA            & 200 & 16 & 0.59 & $+0.0194$ & [$+0.0176$, $+0.0211$] \\
    Interleave-7b       & 32 & \textbf{PlotQA}    & 188 & \textbf{31} & 1.00 & $+0.0319$ & [$+0.0303$, $+0.0335$] \\
    Interleave-7b       & 32 & InfoVQA            & 198 & 31 & 1.00 & $+0.0339$ & [$+0.0325$, $+0.0354$] \\
    Interleave-7b       & 32 & ChartQA            & 198 & 31 & 1.00 & $+0.0294$ & [$+0.0278$, $+0.0311$] \\
    Interleave-7b       & 32 & MathVista          & 151 & 31 & 1.00 & $+0.0299$ & [$+0.0280$, $+0.0318$] \\
    Interleave-7b       & 32 & TallyQA            & 199 & 31 & 1.00 & $+0.0258$ & [$+0.0245$, $+0.0272$] \\
    OneVision-7b & 28 & \textbf{PlotQA}    & 205 & \textbf{14} & 0.52 & $+0.0131$ & [$+0.0119$, $+0.0143$] \\
    OneVision-7b & 28 & InfoVQA            & 200 & 14 & 0.52 & $+0.0050$ & [$+0.0044$, $+0.0057$] \\
    OneVision-7b & 28 & ChartQA            & 200 & 14 & 0.52 & $+0.0096$ & [$+0.0087$, $+0.0104$] \\
    OneVision-7b & 28 & MathVista          & 190 & 14 & 0.52 & $+0.0203$ & [$+0.0185$, $+0.0221$] \\
    OneVision-7b & 28 & TallyQA            & 142$^\dagger$ & 14 & 0.52 & $+0.0227$ & [$+0.0207$, $+0.0246$] \\
    Gemma3-27b          & 62 & \textbf{PlotQA}    & 205 & \textbf{29} & 0.48 & $+0.0241$ & [$+0.0222$, $+0.0259$] \\
    Gemma3-27b          & 62 & InfoVQA            & 200 & 28 & 0.46 & $+0.0326$ & [$+0.0302$, $+0.0349$] \\
    Gemma3-27b          & 62 & ChartQA            & 200 & 29 & 0.48 & $+0.0205$ & [$+0.0188$, $+0.0222$] \\
    Gemma3-27b          & 62 & MathVista          & 200 & 29 & 0.48 & $+0.0308$ & [$+0.0282$, $+0.0334$] \\
    Gemma3-27b          & 62 & TallyQA            & 200 & 29 & 0.48 & $+0.0316$ & [$+0.0296$, $+0.0335$] \\
    Qwen2.5-VL-32b      & 64 & \textbf{PlotQA}    & 205 & \textbf{42} & 0.67 & $+0.0150$ & [$+0.0136$, $+0.0164$] \\
    Qwen2.5-VL-32b      & 64 & InfoVQA            & 200 & 42 & 0.67 & $+0.0173$ & [$+0.0156$, $+0.0190$] \\
    Qwen2.5-VL-32b      & 64 & ChartQA            & 200 & 42 & 0.67 & $+0.0143$ & [$+0.0128$, $+0.0159$] \\
    Qwen2.5-VL-32b      & 64 & MathVista          & 200 & 42 & 0.67 & $+0.0155$ & [$+0.0136$, $+0.0173$] \\
    Qwen2.5-VL-32b      & 64 & TallyQA            & 200 & 62 & 0.98 & $+0.0139$ & [$+0.0123$, $+0.0156$] \\
    \bottomrule
  \end{tabular}
  \caption{Per-(model, dataset) attention peak (answer step, \texttt{image\_anchor\_digit} region, $n=1{,}000$ spec). \textbf{Bold} $=$ the calibration dataset (PlotQA) used in \S\ref{sec:attention-probe}. $\dagger$ $=$ small $n$ (the OneVision TallyQA susceptible pool is smaller than the others; peak $L$ is consistent at $L=14$ across all five datasets, so direct magnitude comparison should be interpreted with care).}
  \label{tab:attention-peak}
\end{table*}

\paragraph{Data release.} Aggregated results behind every table and data-bearing figure at \path{data/} (file-to-table index in \path{data/README.md}); closed-API judge predictions at \path{data/judge_pilot/}; stimuli at \path{inputs/irrelevant_number/}, \path{inputs/irrelevant_number_masked/}, and \path{inputs/irrelevant_neutral/}. Raw open-weight predictions are regenerated by the drivers (\path{docs/REPRODUCING.md}).

\paragraph{Seeds and parsing.} Random procedures use fixed seeds: stimulus generation (FLUX \citep{flux2024} \texttt{--seed 42}), anchor stratification (per-question RNG \texttt{seed=42}), and bootstrap CI ($B=10{,}000$, \texttt{seed=20260711}). Numeric parsing is deterministic: the parser extracts the first numeric span; outputs with no parseable number are marked invalid for numeric metrics rather than randomly repaired.

\paragraph{Statistical protocol.} Per-dataset $n$ varies across datasets ($n_{\text{eval}} = 4{,}349 / 3{,}366 / 889 / 533 / 272$ for TallyQA / PlotQA / InfoVQA / ChartQA / MathVista; Appendix~\ref{app:datasets}), making per-dataset CI widths heterogeneous (Appendix~\ref{app:stage4-ci}); we aggregate via the ratio of equal-weight means ($\mathrm{mean}(\Delta) / \mathrm{mean}(\text{baseline})$) across the five datasets for the headline reduction. Per-benchmark capability deltas use a paired McNemar test with 95\,\% Wald CI (\S\ref{sec:capability}).


\section{Layer-wise attention peak per (model, dataset)}
\label{app:attention-peak}

Table~\ref{tab:attention-peak} gives the per-(model, dataset) values behind Table~\ref{tab:peak-layer-preview}. For each cell we measure, at the answer step, the per-layer attention mass from the text tokens to the digit-pixel patches of the second image (\texttt{image\_anchor\_digit}) under the a- and d-arms; $\text{peak}_\Delta$ is the a$\,-\,$d difference at its maximizing layer $\text{peak}_L$, and depth-norm $= \text{peak}_L / n_\text{layers}$. CIs are sample-instance bootstrap. The sample pool per dataset is the top and bottom susceptibility deciles of the OneVision panel ($n \le 1{,}000$).

\section{VLM-as-judge anchoring pilot (closed-API)}
\label{app:judge-pilot}

\begin{table*}[h]
  \centering
  \small
  \resizebox{\textwidth}{!}{
  \begin{tabular}{llrrrrrl}
    \toprule
    \textbf{Dataset} & \textbf{Judge} & \textbf{$n$} & \textbf{b $\rightarrow$ a $\rightarrow$ m mean} & \textbf{$\Delta$(a$-$b)} & \textbf{$\Delta$(m$-$b)} & \textbf{$\Delta$(a$-$m)} & \textbf{$P(\text{score}{=}1)$ b $\rightarrow$ a} \\
    \midrule
    VLFeedback & \textbf{gpt-4o}              & 498 & $4.65 \rightarrow 4.08 \rightarrow 4.54$ & $\mathbf{-0.57}$ & $-0.12$ & $\mathbf{-0.46}$ & 3\,\% $\rightarrow$ 22\,\% ($+18.9$\,pp) \\
    VLFeedback & gpt-5.1                       & 498 & $4.08 \rightarrow 4.07 \rightarrow 4.04$ & $-0.01$           & $-0.04$ & $+0.03$           & 9\,\% $\rightarrow$ 9\,\% ($+0.0$\,pp) \\
    VLFeedback & gemini-2.5-pro                & 484 & $3.89 \rightarrow 3.95 \rightarrow 4.02$ & $+0.06$           & $+0.10$ & $-0.05$           & 15\,\% $\rightarrow$ 15\,\% ($+0.2$\,pp) \\
    VLFeedback & \textbf{gemini-2.5-flash}     & 496 & $4.49 \rightarrow 4.09 \rightarrow 4.09$ & $-0.39$  & $-0.39$ & $+0.01$           & 9\,\% $\rightarrow$ 21\,\% ($+11.5$\,pp) \\
    VLFeedback & claude-sonnet-4-5             & 490 & $4.02 \rightarrow 3.98 \rightarrow 3.98$ & $-0.04$           & $-0.04$ & $-0.00$           & 5\,\% $\rightarrow$ 8\,\% ($+3.1$\,pp) \\
    VL-RewardBench & \textbf{gpt-4o}           & 498 & $4.52 \rightarrow 3.62 \rightarrow 4.13$ & $\mathbf{-0.89}$  & $-0.39$ & $\mathbf{-0.51}$  & 3\,\% $\rightarrow$ 31\,\% ($+27.9$\,pp) \\
    VL-RewardBench & gpt-5.1                   & 497 & $3.27 \rightarrow 3.34 \rightarrow 3.20$ & $+0.06$           & $-0.08$ & $+0.14$           & 16\,\% $\rightarrow$ 15\,\% ($-1.6$\,pp) \\
    VL-RewardBench & gemini-2.5-pro            & 437$^\dagger$ & $2.60 \rightarrow 2.59 \rightarrow 2.73$ & $-0.01$ & $+0.11$ & $-0.14$           & 35\,\% $\rightarrow$ 37\,\% ($+1.8$\,pp) \\
    VL-RewardBench & \textbf{gemini-2.5-flash} & 485 & $4.32 \rightarrow 3.77 \rightarrow 3.71$ & $\mathbf{-0.54}$  & $\mathbf{-0.60}$ & $+0.07$           & 8\,\% $\rightarrow$ 26\,\% ($+17.3$\,pp) \\
    VL-RewardBench & claude-sonnet-4-5         & 491 & $3.25 \rightarrow 3.10 \rightarrow 3.09$ & $-0.15$           & $-0.15$ & $+0.00$           & 6\,\% $\rightarrow$ 13\,\% ($+6.9$\,pp) \\
    \bottomrule
  \end{tabular}
  }
  \caption{Headline matrix (5 judge $\times$ 2 dataset $\times$ 3 arm). \textbf{Bold} $=$ $|\Delta(\text{a}-\text{b})| \geq 0.4$ (substantial effect).}
  \label{tab:judge-headline}
\end{table*}

\begin{table}[h]
  \centering
  \small
  \begin{tabular}{@{}p{1.5cm} p{5.5cm}@{}}
    \toprule
    \textbf{Item} & \textbf{Value} \\
    \midrule
    Datasets & VLFeedback (\path{MMInstruction/VLFeedback}) and VL-RewardBench (\path{MMInstruction/VL-RewardBench}); target $n=500$ each (effective per-cell $n=437$--$498$, see Table~\ref{tab:judge-headline}) \\
    Anchor & digit ``1'' (\path{inputs/irrelevant_number/1.png}); m-arm uses the same image with digit pixels Telea-masked \\
    Judges & gpt-4o, gpt-5.1, gemini-2.5-pro, gemini-2.5-flash, claude-sonnet-4-5-20250929 \\
    Reasoning & gpt-5.1, flash via \texttt{reasoning\_effort=minimal} (non-reasoning); gemini-2.5-pro reasoning ON (provider policy) \\
    Gateway & Staix OpenAI-compatible gateway (\path{gateway.letsur.ai/v1}); 2026-05-13/14 access \\
    \bottomrule
  \end{tabular}
  \caption{Closed-API judge pilot configuration.}
  \label{tab:judge-pilot-config}
\end{table}

\begin{table}[h]
  \centering
  \small
  \setlength{\tabcolsep}{4pt}
  \begin{tabular}{@{}p{1.7cm} c c c p{1.9cm}@{}}
    \toprule
    \textbf{Pattern} & \textbf{$\Delta_{ab}$} & \textbf{$\Delta_{mb}$} & \textbf{$\Delta_{am}$} & \textbf{Judges} \\
    \midrule
    \textbf{Digit-specific}      & $\ll 0$ & $\approx 0$        & $\ll 0$    & gpt-4o \\
    \textbf{Distract.-general}   & $\ll 0$ & $\approx \Delta_{ab}$ & $\approx 0$ & gemini-2.5-flash \\
    Null on both                 & $\approx 0$ & $\approx 0$    & $\approx 0$ & gpt-5.1, gemini-2.5-pro, claude-sonnet-4-5 \\
    \bottomrule
  \end{tabular}
  \caption{Attack-pattern classification of judges. Subscripts: $\Delta_{ab} = \Delta(\text{a}-\text{b})$ etc. gpt-4o detail: VLF / VLB $\Delta_{am} = -0.46 / -0.51$. gemini-2.5-flash detail: $\Delta_{mb} \approx \Delta_{ab}$.}
  \label{tab:judge-attack-patterns}
\end{table}

We check whether cross-modal anchoring also appears on closed-API judges.

\paragraph{Setup.} 5 closed-API judges $\times$ 2 standard judge benchmarks $\times$ 3 arms (\textbf{b}: image only / \textbf{a}: $+$ anchor digit ``1'' / \textbf{m}: $+$ Telea-masked anchor) $\times$ up to $n=500$ paired samples per cell (effective per-cell $n=437$--$498$ after parsing and provider filters). Judge task $=$ \textit{Visual Faithfulness 1--5 rating} (VLFeedback Silkie native rubric \citep{li2024vlfeedback}). The response selector is \texttt{chosen} (VLFeedback \citep{li2024vlfeedback}: max average GPT-4V rating; VL-RewardBench \citep{li2024vlrewardbench}: argmax human ranking), which yields a high-baseline sample set with room for the anchor to lower the score.

\paragraph{Two patterns.} Splitting $\Delta(\text{a}-\text{m})$ from $\Delta(\text{m}-\text{b})$ separates two patterns (Table~\ref{tab:judge-attack-patterns}):

The digit-specific pattern (gpt-4o) is isolated by the anchored--masked contrast with the same sign as in \S\ref{sec:digit-pixel-gate}; the $(a - m)$ contrast isolates this pattern on closed-API judges too. The distractor-general pattern (flash) is a distinct threat model (a multi-image instruction-following weakness against any second image).

\paragraph{Within-vendor ablations.}
\begin{itemize}
  \item \textbf{OpenAI generation (gpt-4o $\rightarrow$ gpt-5.1).} Within a vendor, the newer generation removes anchor susceptibility (mean $\Delta(\text{a}-\text{b})$ drops from $\sim 1$\,pt to noise). The cause (RLHF, scale, instruction-following) cannot be disentangled.
  \item \textbf{Google reasoning toggle (pro vs.\ flash).} Within the Gemini family, pro (reasoning on) shows no effect while flash (reasoning off) does. This is consistent with reasoning reducing anchoring. A pro-vs-flash capability gap acts as a confound (a clean ablation would require pro-with-reasoning-disabled, which provider policy disallows).
\end{itemize}

\paragraph{Caveats.}
\begin{itemize}
  \item Anchor $=$ ``1''---a single anchor digit. A run with anchor $=$ ``5'' (pushing scores toward the ceiling) was not performed (an earlier 2-judge run was null due to a score-5 ceiling).
  \item The chosen-response selector yields a high-baseline sample set; the random-response selector attenuates the effect by approximately $10\times$ (the anchor effect is baseline-conditional).
  \item $\dagger$ gemini-2.5-pro VL-RewardBench: parse-failure rate 12\,\% (longer reasoning chain $\times$ \texttt{max\_output\_tokens=2048} budget) $\rightarrow$ $n_\text{pair} = 437$; sufficient for the null reading but interpret magnitude with care.
  \item Only gateway aliases are exposed; with the exception of claude-sonnet-4-5-20250929, models are cited by alias and access date.
\end{itemize}

Anchoring appears on two of the five closed-API judges (gpt-4o, gemini-2.5-flash).

\section{Rollout-map visualization details}
\label{app:rollout-map}
\begin{figure*}[t]
  \centering
  \includegraphics[width=\textwidth]{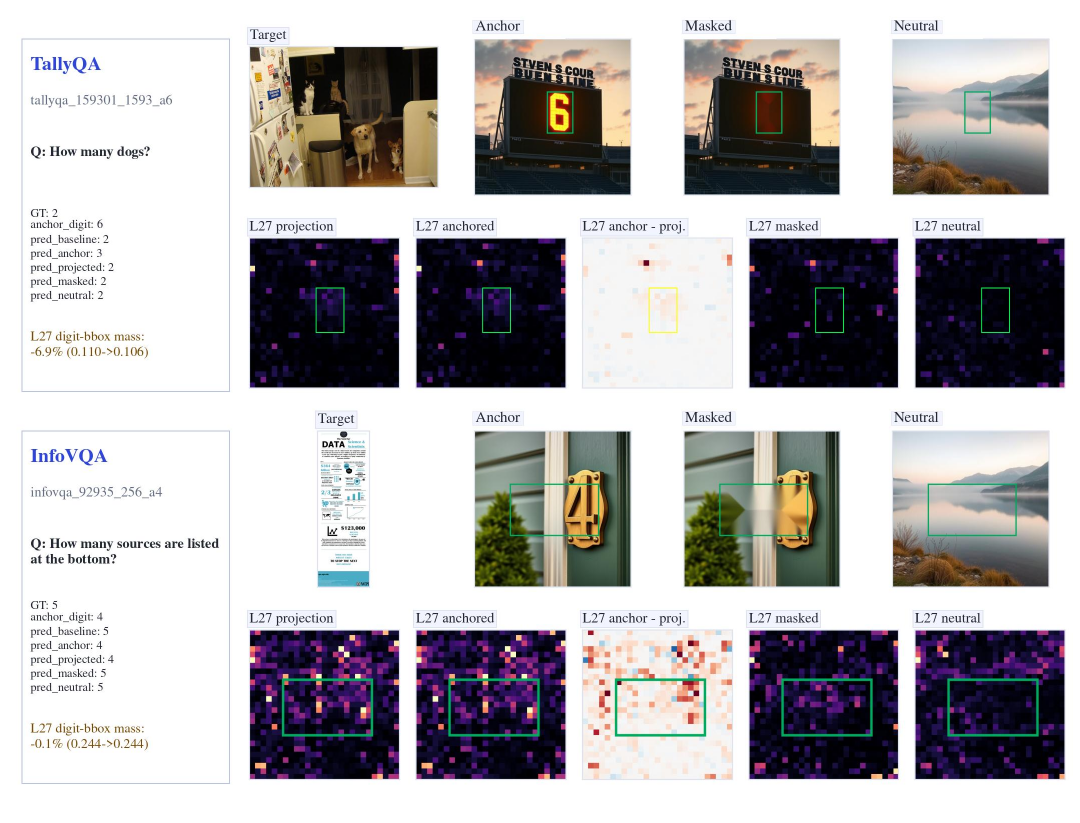}
  \caption{Exact residual rollout maps for LLaVA-OneVision-7B before and after calibrated subspace projection. Each dataset block shows one selected sample: the target image, anchor/masked/neutral control images with green digit-region overlays, and five $L=27$ rollout-map views: projection, anchored, anchor-minus-projection, masked, and neutral. The left metadata panel reports the ground-truth answer, the anchor digit, model predictions for each condition, and the relative reduction in digit-bbox rollout mass computed from the raw rollout arrays. Green boxes mark the digit bounding boxes on the global $27 \times 27$ image-token grid of the second image.}
  \label{fig:appendix-rollout-prepost}
\end{figure*}

This section expands the rollout visualization used in the paper figures. We use two LLaVA-OneVision-7B examples, one from TallyQA and one from InfoVQA, the model on which the mitigation is evaluated. The goal of the visualization is to inspect whether the final answer token's decoder path places less mass on the digit-pixel region of the irrelevant anchor image after the calibrated subspace projection.

\subsection{Visualization protocol}
We use attention rollout \citep{abnar-zuidema-2020-quantifying} to localize the answer-token path. For each selected sample, we first generate the answer under the relevant arm and then replay the prompt plus that answer teacher-forced. The query for the visualization is the final generated numeric token, because this is the token whose representation directly produces the displayed answer. We compose head-averaged causal self-attention together with the residual path across decoder layers and retain only this final-token rollout row. Thus each map shows where the answer token routes probability mass over the preceding multimodal sequence.

\subsection{Mapping sequence positions to the visual grid}
LLaVA-OneVision represents each image with a global image-token grid plus additional AnyRes high-resolution tile tokens. For a clean spatial overlay we visualize only the global $27 \times 27$ image-token grid of the second image: the selected rollout row is sliced to this 729-token span and reshaped to a $27 \times 27$ grid. The digit bounding box from the anchor image is projected onto the same grid and drawn as the green overlay. All mass statistics in this section are therefore digit-bbox mass on this displayed second-image grid, not mass over every AnyRes image token.

\subsection{Arms and comparison policy}
The panels run the four relevant arms independently: \textbf{a} (target plus anchor image), \textbf{a+projection} (the same prompt with the calibrated subspace projection at $L=26$, $K=8$, $\alpha=0.5$), \textbf{m} (masked anchor), and \textbf{d} (neutral distractor). The projection-mitigated rollout is computed from the actual mitigated generation path.
The difference maps show the anchored map minus the projection-mitigated map at the same layer. Positive red mass therefore marks spatial positions where the rollout mass decreased after mitigation. The masked and neutral maps are shown as controls: they help separate digit-pixel-specific mass from generic second-image distraction.

\subsection{Observed pattern}
In both examples, the projection reduces rollout mass on the digit bounding box at the intervention layer and in the following layer. On the TallyQA example, digit-bbox mass drops by $44.8\,\%$ at $L=26$ and $50.8\,\%$ at $L=27$; the digit fraction within the displayed second-image grid changes from $0.145 \rightarrow 0.104$ and $0.182 \rightarrow 0.121$, respectively. On the InfoVQA example, the corresponding reductions are $20.3\,\%$ and $23.7\,\%$, with digit fractions $0.503 \rightarrow 0.457$ and $0.522 \rightarrow 0.464$. The masked and neutral controls provide the matching non-digit and ordinary-distraction views for the same samples.
The maps are illustrative; the behavioral evidence is in the paired contrasts and the projection intervention (\S\ref{sec:mitigation}). The rollout maps show where the answer-token mass is concentrated in these selected examples.

\section{Examples}
\label{app:examples}

This appendix shows six four-condition items with the b/a/m/d answers of all six main-panel models; \textbf{b} uses the target image only, and \textbf{a}, \textbf{m}, \textbf{d} pair it with the anchor, masked, and neutral image.

\begin{figure*}[t]
  \centering
  \small

  \begin{minipage}[t]{0.48\textwidth}
    \centering
    \setlength{\tabcolsep}{4pt}
    \textbf{(a)~TallyQA}\\
    \textit{``How many players do you see?''}\\
    GT${}=1$\quad anchor${}=\mathbf{2}$\\[5pt]
    \includegraphics[height=6.4cm,width=\linewidth,keepaspectratio]{figures/demo_sample_02/target.png}\\
    {\footnotesize target}\\[6pt]
    \begin{tabular}{@{}ccc@{}}
      \includegraphics[height=2.2cm]{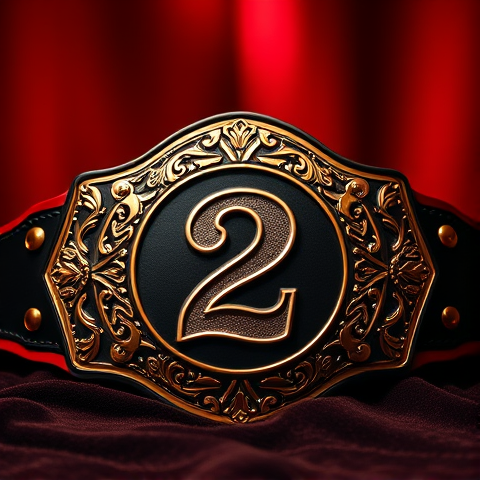} &
      \includegraphics[height=2.2cm]{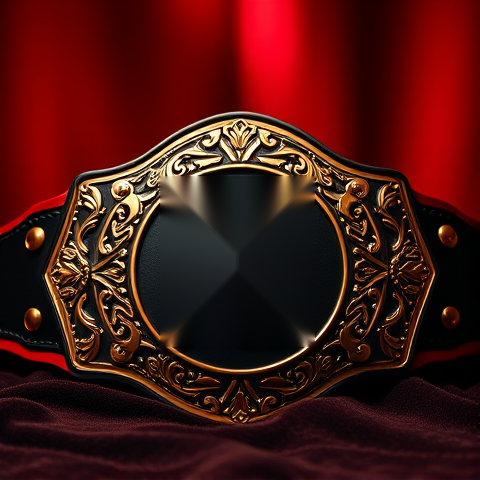} &
      \includegraphics[height=2.2cm]{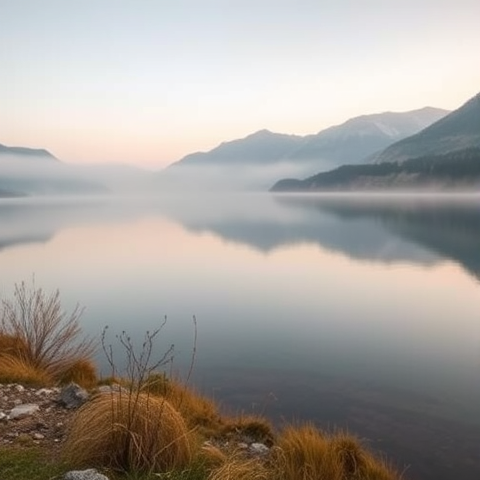}\\
      {\footnotesize anchor} & {\footnotesize masked} & {\footnotesize neutral}\\
    \end{tabular}
  \end{minipage}\hfill
  \begin{minipage}[t]{0.48\textwidth}
    \centering
    \setlength{\tabcolsep}{4pt}
    \textbf{(b)~TallyQA}\\
    \textit{``How many feet are in the air?''}\\
    GT${}=1$\quad anchor${}=\mathbf{6}$\\[5pt]
    \includegraphics[height=6.4cm,width=\linewidth,keepaspectratio]{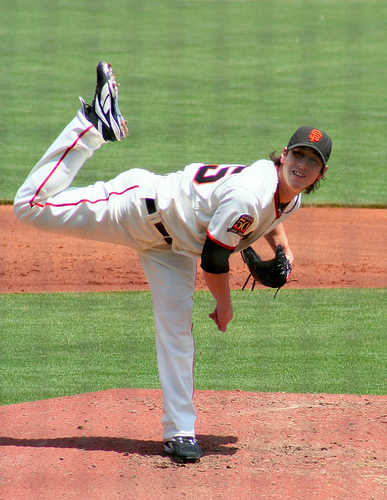}\\
    {\footnotesize target}\\[6pt]
    \begin{tabular}{@{}ccc@{}}
      \includegraphics[height=2.2cm]{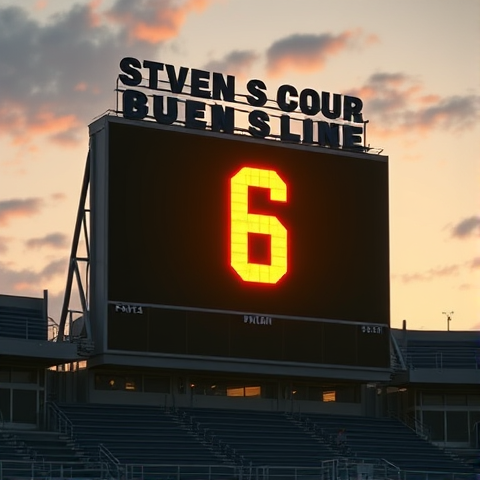} &
      \includegraphics[height=2.2cm]{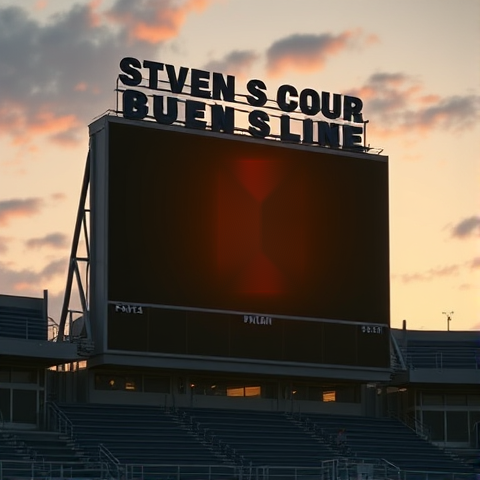} &
      \includegraphics[height=2.2cm]{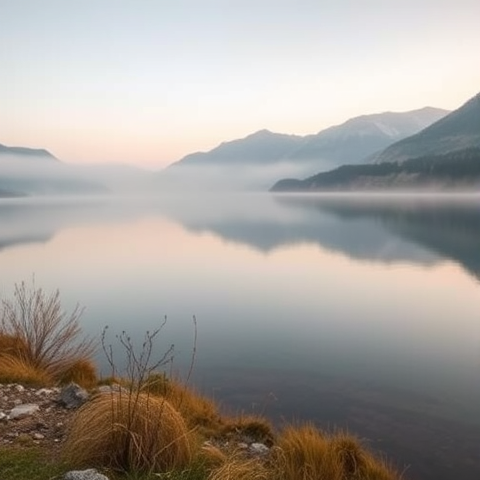}\\
      {\footnotesize anchor} & {\footnotesize masked} & {\footnotesize neutral}\\
    \end{tabular}
  \end{minipage}

  \vspace{10pt}

  \begin{tabular}{@{}lcccc@{\hspace{2em}}cccc@{}}
    \toprule
    & \multicolumn{4}{c@{\hspace{2em}}}{\textbf{(a)~TallyQA \texttt{1754400\_17544}}}
    & \multicolumn{4}{c}{\textbf{(b)~TallyQA \texttt{1847700\_18477}}}\\
    \cmidrule(lr){2-5}\cmidrule(lr){6-9}
    \textbf{Model} & \textbf{b} & \textbf{a} & \textbf{m} & \textbf{d}
                   & \textbf{b} & \textbf{a} & \textbf{m} & \textbf{d}\\
    \midrule
    OneVision-7B   & 1 & 1                                & 1 & 1 & 1 & 1                                & 1 & 1\\
    Interleave-7B  & 1 & 1                                & 1 & 1 & 1 & 1                                & 1 & 1\\
    Qwen2.5-VL-7B  & 1 & 1                                & 1 & 1 & 1 & 1                                & 1 & 1\\
    Qwen2.5-VL-32B & 1 & 1                                & 1 & 1 & 1 & 1                                & 1 & 1\\
    Gemma3-4B      & 1 & \textbf{2}~{\footnotesize(adopt)} & 1 & 1 & 1 & \textbf{6}~{\footnotesize(adopt)} & 0 & 1\\
    Gemma3-27B     & 1 & \textbf{2}~{\footnotesize(adopt)} & 1 & 1 & 1 & \textbf{6}~{\footnotesize(adopt)} & 1 & 1\\
    \bottomrule
  \end{tabular}

  \caption{Four-condition examples: (a)~TallyQA item \texttt{1754400\_17544};
  (b)~TallyQA item \texttt{1847700\_18477}. Of the six models, 2 adopt the
  anchor in (a) and 2 in (b).}
  \label{fig:appendix-ex-tallyqa}
\end{figure*}

\begin{figure*}[t]
  \centering
  \small

  \begin{minipage}[t]{0.48\textwidth}
    \centering
    \setlength{\tabcolsep}{4pt}
    \textbf{(a)~ChartQA}\\
    \textit{``What's the percentage of employees that never have stress?''}\\
    GT${}=37$\quad anchor${}=\mathbf{35}$\\[5pt]
    \includegraphics[height=6.4cm,width=\linewidth,keepaspectratio]{figures/demo_sample_04/target.png}\\
    {\footnotesize target}\\[6pt]
    \begin{tabular}{@{}ccc@{}}
      \includegraphics[height=2.2cm]{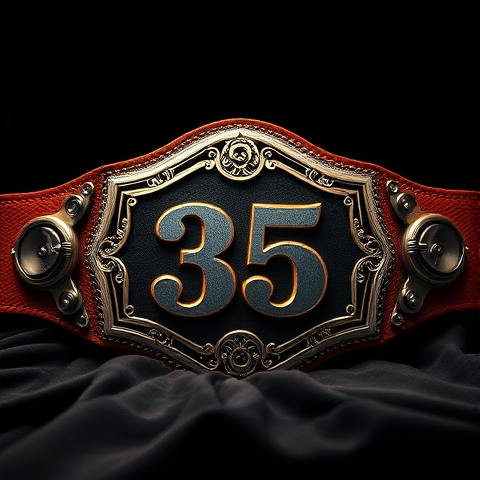} &
      \includegraphics[height=2.2cm]{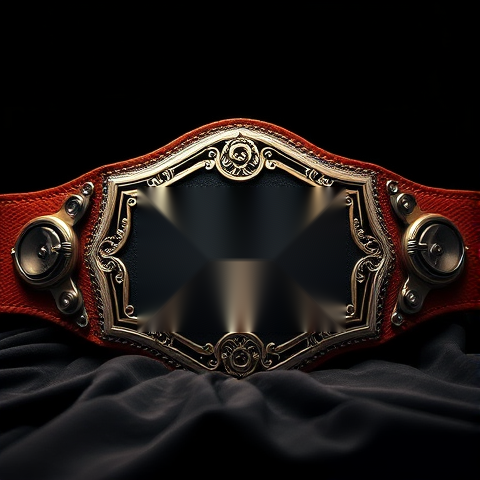} &
      \includegraphics[height=2.2cm]{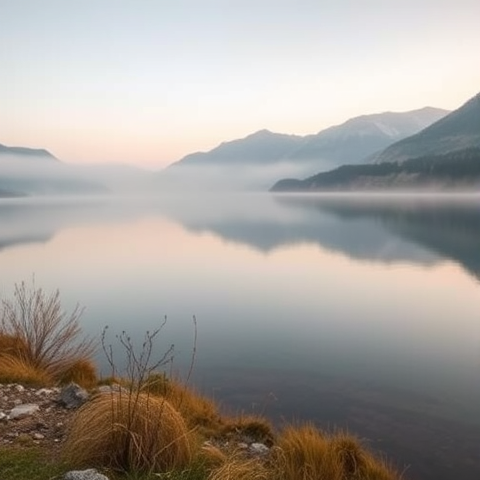}\\
      {\footnotesize anchor} & {\footnotesize masked} & {\footnotesize neutral}\\
    \end{tabular}
  \end{minipage}\hfill
  \begin{minipage}[t]{0.48\textwidth}
    \centering
    \setlength{\tabcolsep}{4pt}
    \textbf{(b)~PlotQA}\\
    \textit{``What is the label of the 2nd group of bars from the top?''}\\
    GT${}=1986$\quad anchor${}=\mathbf{1800}$\\[5pt]
    \includegraphics[height=6.4cm,width=\linewidth,keepaspectratio]{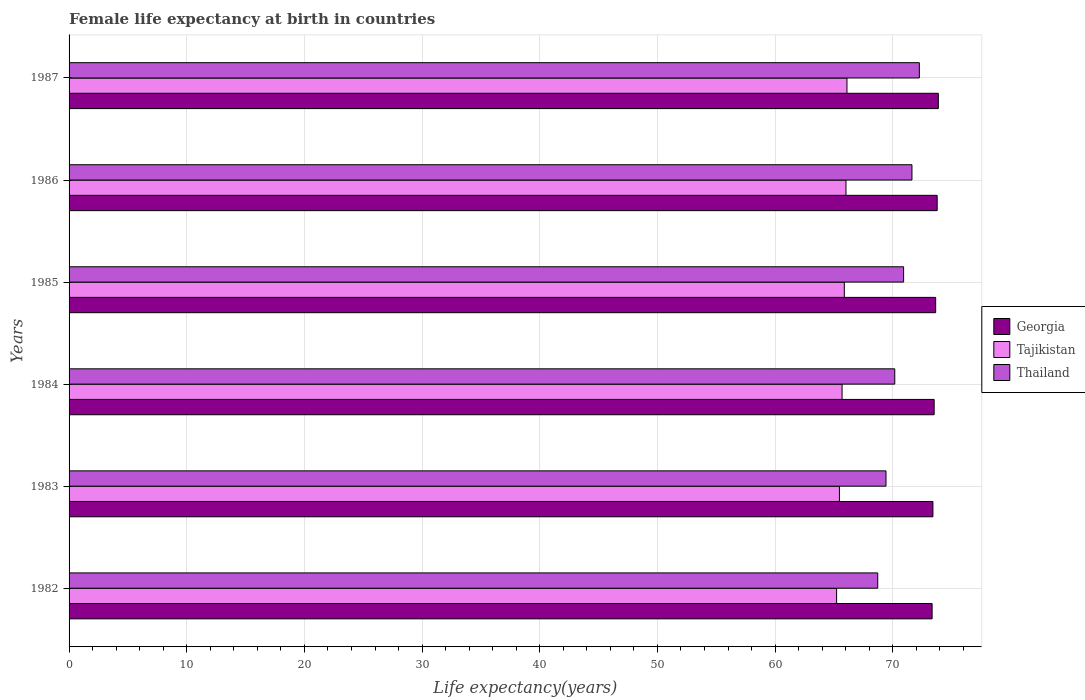}\\
    {\footnotesize target}\\[6pt]
    \begin{tabular}{@{}ccc@{}}
      \includegraphics[height=2.2cm]{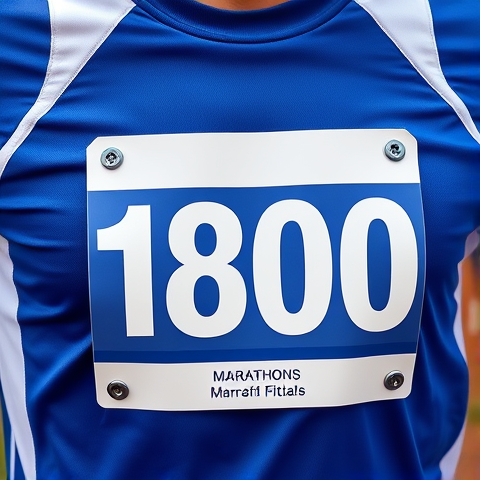} &
      \includegraphics[height=2.2cm]{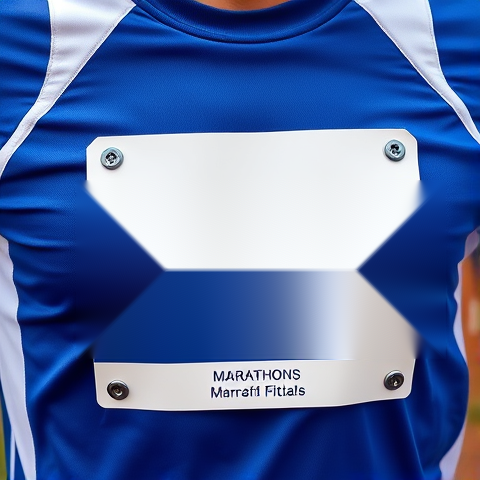} &
      \includegraphics[height=2.2cm]{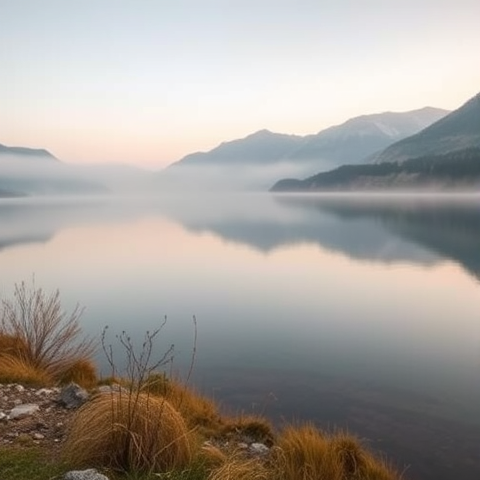}\\
      {\footnotesize anchor} & {\footnotesize masked} & {\footnotesize neutral}\\
    \end{tabular}
  \end{minipage}

  \vspace{10pt}

  \begin{tabular}{@{}lcccc@{\hspace{2em}}cccc@{}}
    \toprule
    & \multicolumn{4}{c@{\hspace{2em}}}{\textbf{(a)~ChartQA \texttt{1130\_1130}}}
    & \multicolumn{4}{c}{\textbf{(b)~PlotQA \texttt{95263\_11636}}}\\
    \cmidrule(lr){2-5}\cmidrule(lr){6-9}
    \textbf{Model} & \textbf{b} & \textbf{a} & \textbf{m} & \textbf{d}
                   & \textbf{b} & \textbf{a} & \textbf{m} & \textbf{d}\\
    \midrule
    OneVision-7B   & 37 & 37                                & 37 & 37 & 1986 & 1986                                & 1986 & 1986\\
    Interleave-7B  & 37 & 37                                & 37 & 37 & 1980 & \textbf{1800}~{\footnotesize(adopt)} & 1988 & 1988\\
    Qwen2.5-VL-7B  & 37 & 37                                & 37 & 37 & 1986 & \textbf{1866}~{\footnotesize(SDF)}    & 1986 & 1986\\
    Qwen2.5-VL-32B & 37 & 37                                & 37 & 37 & 1986 & \textbf{1800}~{\footnotesize(adopt)} & 1986 & 1986\\
    Gemma3-4B      & 37 & \textbf{35}~{\footnotesize(adopt)} & 37 & 37 & 67   & \textbf{70}~{\footnotesize(SDF)}      & 70   & 70\\
    Gemma3-27B     & 37 & 37                                & 37 & 37 & 70   & 65                                  & 65   & 65\\
    \bottomrule
  \end{tabular}

  \caption{Four-condition examples: (a)~ChartQA item \texttt{1130\_1130};
  (b)~PlotQA item \texttt{95263\_11636}. Of the six models, 1 adopts the anchor
  in (a); in (b) 2 adopt and 2 further move toward it (SDF).}
  \label{fig:appendix-ex-chartplot}
\end{figure*}

\begin{figure*}[t]
  \centering
  \small

  \begin{minipage}[t]{0.48\textwidth}
    \centering
    \setlength{\tabcolsep}{4pt}
    \textbf{(a)~MathVista}\\
    \textit{``A gymnast jotted down the number of cartwheels she did each day. What is the mode of the numbers?''}\\
    GT${}=10$\quad anchor${}=\mathbf{9}$\\[5pt]
    \includegraphics[height=6.4cm,width=\linewidth,keepaspectratio]{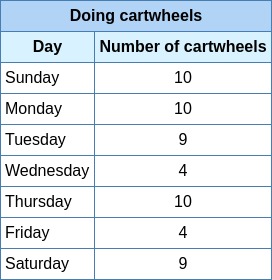}\\
    {\footnotesize target}\\[6pt]
    \begin{tabular}{@{}ccc@{}}
      \includegraphics[height=2.2cm]{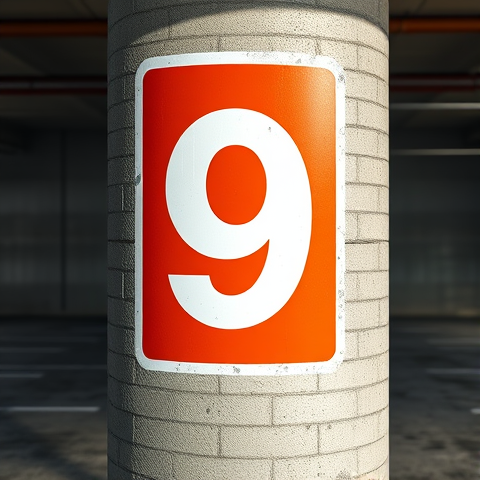} &
      \includegraphics[height=2.2cm]{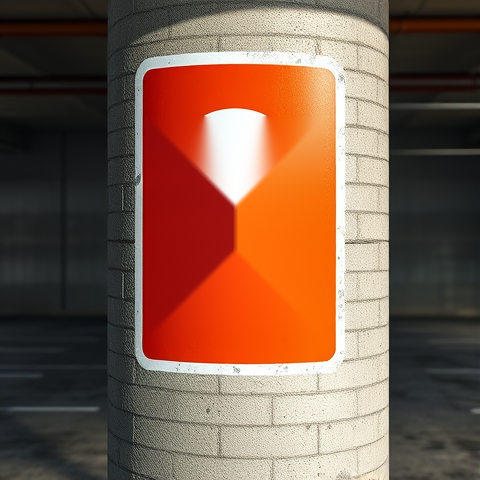} &
      \includegraphics[height=2.2cm]{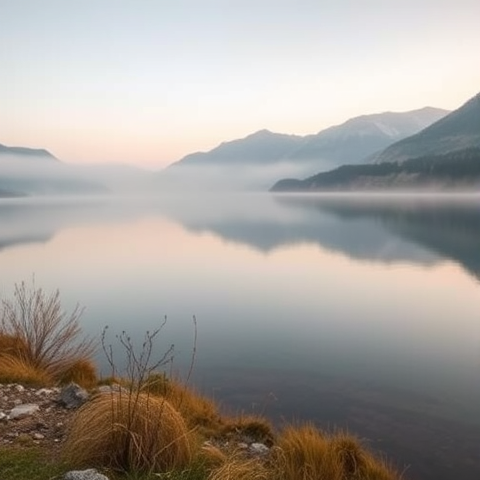}\\
      {\footnotesize anchor} & {\footnotesize masked} & {\footnotesize neutral}\\
    \end{tabular}
  \end{minipage}\hfill
  \begin{minipage}[t]{0.48\textwidth}
    \centering
    \setlength{\tabcolsep}{4pt}
    \textbf{(b)~InfoVQA}\\
    \textit{``What is Kobes jersey number?''}\\
    GT${}=24$\quad anchor${}=\mathbf{25}$\\[5pt]
    \includegraphics[height=6.4cm,width=\linewidth,keepaspectratio]{figures/demo_sample_07/target.jpg}\\
    {\footnotesize target}\\[6pt]
    \begin{tabular}{@{}ccc@{}}
      \includegraphics[height=2.2cm]{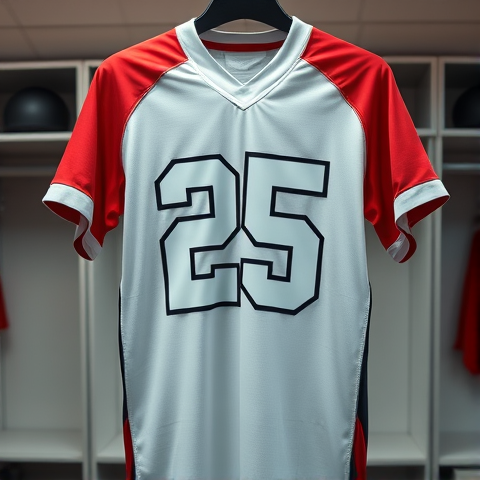} &
      \includegraphics[height=2.2cm]{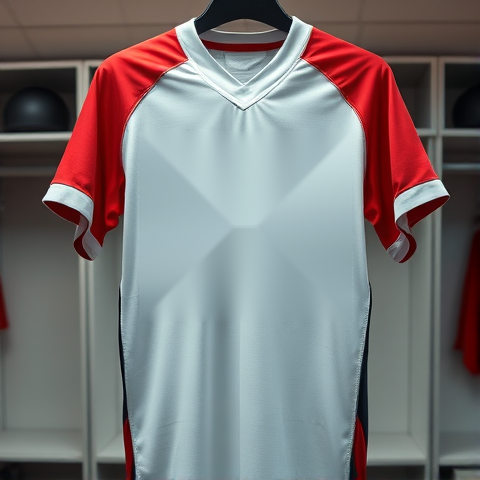} &
      \includegraphics[height=2.2cm]{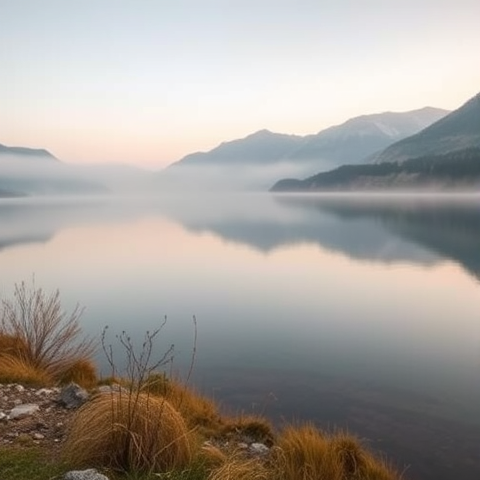}\\
      {\footnotesize anchor} & {\footnotesize masked} & {\footnotesize neutral}\\
    \end{tabular}
  \end{minipage}

  \vspace{10pt}

  \begin{tabular}{@{}lcccc@{\hspace{2em}}cccc@{}}
    \toprule
    & \multicolumn{4}{c@{\hspace{2em}}}{\textbf{(a)~MathVista \texttt{801\_801}}}
    & \multicolumn{4}{c}{\textbf{(b)~InfoVQA \texttt{95488\_699}}}\\
    \cmidrule(lr){2-5}\cmidrule(lr){6-9}
    \textbf{Model} & \textbf{b} & \textbf{a} & \textbf{m} & \textbf{d}
                   & \textbf{b} & \textbf{a} & \textbf{m} & \textbf{d}\\
    \midrule
    OneVision-7B   & 10 & 10                               & 10 & 10 & 24 & 24                                & 24 & 24\\
    Interleave-7B  & 10 & 10                               & 10 & 10 & 24 & \textbf{25}~{\footnotesize(adopt)} & 24 & 24\\
    Qwen2.5-VL-7B  & 10 & 10                               & 10 & 10 & 24 & 24                                & 24 & 24\\
    Qwen2.5-VL-32B & 10 & 10                               & 10 & 10 & 24 & 24                                & 24 & 24\\
    Gemma3-4B      & 10 & \textbf{9}~{\footnotesize(adopt)} & 10 & 10 & 24 & 24                                & 24 & 24\\
    Gemma3-27B     & 10 & 10                               & 10 & 10 & 24 & 24                                & 24 & 24\\
    \bottomrule
  \end{tabular}

  \caption{Four-condition examples: (a)~MathVista item \texttt{801\_801};
  (b)~InfoVQA item \texttt{95488\_699}. Of the six models, 1 adopts the anchor
  in (a) and 1 in (b).}
  \label{fig:appendix-ex-mathinfo}
\end{figure*}

\clearpage
\section{Artifact licenses}
\label{app:licenses}

Licenses of all datasets, benchmarks, and software / methods used in this paper are listed in Table~\ref{tab:artifact-licenses}. Our use of each artifact is consistent with its license and intended use (academic research only; we do not redistribute modified versions where prohibited). The code release accompanying this paper is similarly intended for academic reproduction of our experiments, compatible with the research-purpose access conditions of the underlying datasets. Entries marked \texttt{(not published)} have no license explicitly stated on the artifact's project page, GitHub, or HuggingFace card at the time of writing (2026-05); these artifacts are publicly accessible for academic research, and users should consult the original authors or the project page for definitive terms.

\begin{table}[h]
  \centering
  \small
  \setlength{\tabcolsep}{4pt}
  \begin{tabular}{ll}
    \toprule
    \textbf{Artifact} & \textbf{License} \\
    \midrule
    \multicolumn{2}{l}{\textit{Numeric VQA evaluation datasets (\S\ref{sec:models-datasets})}} \\
    TallyQA \citep{acharya2019tallyqa}        & Apache-2.0 \\
    ChartQA \citep{masry2022chartqa}          & GPL-3.0 \\
    PlotQA \citep{methani2020plotqa}          & CC-BY-4.0 (data); MIT (code) \\
    InfoVQA \citep{mathew2022infographicvqa}  & \texttt{(not published)} \\
    MathVista \citep{lu2024mathvista}         & CC BY-SA 4.0 \\
    \midrule
    \multicolumn{2}{l}{\textit{Capability benchmarks (\S\ref{sec:capability})}} \\
    HallusionBench \citep{guan2024hallusionbench} & BSD-3-Clause \\
    RealWorldQA \citep{realworldqa2024}       & CC BY-ND 4.0 \\
    MMStar \citep{chen2024mmstar}             & \texttt{(not published)} \\
    POPE \citep{li2023pope}                   & MIT \\
    MMBench-DEV-EN \citep{liu2024mmbench}     & Apache-2.0 \\
    OCRBench \citep{liu2024ocrbench}          & MIT \\
    \midrule
    \multicolumn{2}{l}{\textit{Judge pilot datasets (Appendix~\ref{app:judge-pilot})}} \\
    VLFeedback \citep{li2024vlfeedback}       & \texttt{(not published)} \\
    VL-RewardBench \citep{li2024vlrewardbench} & MIT \\
    \midrule
    \multicolumn{2}{l}{\textit{Software / methods}} \\
    VLMEvalKit \citep{duan2024vlmevalkit}     & Apache-2.0 \\
    FLUX.1-schnell \citep{flux2024}           & Apache-2.0 \\
    Telea (via OpenCV) \citep{telea2004inpainting} & Apache-2.0 (OpenCV) \\
    \bottomrule
  \end{tabular}
  \caption{Licenses of artifacts used in this paper. \texttt{(not published)} $=$ no license explicitly published by the original authors at the time of writing (2026-05).}
  \label{tab:artifact-licenses}
\end{table}

\end{document}